\documentclass[10pt,twocolumn,letterpaper]{article}

\usepackage{makecell}
\usepackage{bm}
\usepackage{multirow}
\usepackage{pgfplots}
\pgfplotsset{compat=1.18}
\usepackage{bbding}
\usepackage{graphicx}
\usepackage{subcaption}
\usepackage{amsmath}
\usepackage{float}
\usepackage[pagenumbers]{cvpr} 

\definecolor{cvprblue}{rgb}{0.21,0.49,0.74}
\usepackage[pagebackref,breaklinks,colorlinks,allcolors=cvprblue]{hyperref}
\definecolor{cvprblue}{rgb}{0.21,0.49,0.74}
\usepackage[pagebackref,breaklinks,colorlinks,allcolors=cvprblue]{hyperref}
\definecolor{MyGreen}{RGB}{120, 200, 0}

\def\confName{CVPR}
\def\confYear{2027}

\title{
NAGDiff: Pixel-Space Diffusion with Null-Space Guidance and Adaptive Token Granularity for Image Super-Resolution
}

\author{First Author\\
Institution1\\
Institution1 address\\
{\tt\small firstauthor@i1.org}
\and
Second Author\\
Institution2\\
First line of institution2 address\\
{\tt\small secondauthor@i2.org}
}

\author{
    Hao Chen$^{1,2}$ \quad
    Junyang Chen$^{1,2}$ \quad
    Jinshan Pan$^{1}$ \quad
    Xindong Zhang$^{2}$ \quad
    Jiangxin Dong$^{1}$\thanks{Corresponding author} \\
    $^{1}$Nanjing University of Science and Technology \quad
    $^{2}$OPPO Research Institute \\
    \url{https://github.com/Chanson94/NAGDiff}
}

\begin{document}
\maketitle
\begin{abstract}
Few-step diffusion models enable perceptually realistic image super-resolution, yet generative refinement can alter structures already supported by low-quality observations. 
We propose NAGDiff, a two-step pixel-space diffusion framework that makes generative refinement selective in perturbation direction, representation granularity, and supervision. 
NAGDiff first reconstructs a structural anchor and then refines its details through null-space-guided re-noising.
Specifically, re-noising 
perturbations
are approximately projected onto the local Jacobian null space of a learned smoothing operator to suppress perturbation-induced first-order changes in the smoothed anchor. 
To allocate fine-grained computation according to restoration needs, adaptive token granularity predicts the reconstruction gains of fine over coarse tokenization and adds fine tokens to high-gain regions while retaining coarse tokens
across the image. 
During training, we separate distribution matching from teacher-guided semantic refinement, using adversarial supervision from high-quality images for distribution alignment and conditional guidance from a frozen teacher for semantic refinement. 
Experiments demonstrate 
favorable perceptual quality 
while maintaining structural fidelity compared with state-of-the-art methods.

\end{abstract}
\vspace{-3mm}
\section{Introduction}
\label{sec:intro}

Recent diffusion-based methods have substantially advanced single-image super-resolution (SISR), particularly in recovering perceptually realistic textures from severely degraded observations \cite{FaithDiff,OSEDiff,PiSA-SR,TVT, HYPIR,OMGSR, GDPO-SR, CODSR}. By exploiting powerful generative priors, these methods can generate high-frequency content that is difficult to infer from low-quality (LQ) inputs alone. However, this capability also introduces a fundamental tension: the reconstructed image should contain plausible details while remaining faithful to the structures already supported by the observation. This tension becomes particularly pronounced in few-step diffusion models, where limited sampling steps leave little room to gradually correct structural deviations. 

Existing methods mainly improve this trade-off from two complementary perspectives. 
One line of work strengthens LQ conditioning by directly feeding the observation into the diffusion model \cite{OSEDiff,PiSA-SR,TVT, FluxSR}, which helps preserve reliable structures but provides limited cues for inherently missing high-frequency content. 
Another line better activates generative priors through distribution alignment or re-noising methods \cite{OMGSR,GDPO-SR,CODSR}, but unconstrained perturbations may modify structures that are already determined by the input.
%
The observations suggest that \emph{the key question is not simply how strongly a generative prior should be used, but along which directions it should be allowed to modify the reconstruction}.

We address this problem by distinguishing observation-supported structures from observation-ambiguous details. The former should remain stable during generative refinement, whereas the latter require additional prior knowledge for plausible reconstruction. Ideally, diffusion refinement should therefore operate along directions that can alter missing details while minimally affecting the information already supported by the LQ observation. Directly identifying such directions, however, is nontrivial because the degradation process is unknown and highly complex in real-world SISR. To address this issue, \emph{we introduce a learned smoothing model that captures observation-supported image structures and use its local Jacobian to characterize structure-sensitive variations}. Perturbations approximately lying in the Jacobian null space induce little first-order change to the smoothed observation, providing a principled direction for detail refinement without freely disturbing established structures. This perspective turns generative restoration from unconstrained detail generation into observation-aware selective refinement.

Selective refinement is also needed at the representation level. Pixel-space diffusion avoids the compression-induced information loss of latent diffusion and is therefore attractive for high-fidelity restoration. Yet its performance and efficiency depend strongly on token granularity. Uniformly coarse patches may overlook fine textures and thin structures, while uniformly fine patches substantially increase token numbers and computational cost \cite{HyperDiT}. 
More importantly, the need for fine-grained modeling is spatially nonuniform: texture-rich and structurally complex regions require substantially higher representation capacity than smooth or low-detail regions. 
%
%
Therefore, using the same token granularity everywhere is inefficient for restoration. 
\emph{A more desirable strategy is to dynamically allocate fine-grained representations only 
to regions with greater expected reconstruction gains, while retaining coarse representations elsewhere to preserve global modeling efficiency.}

A further challenge lies in how generative refinement is optimized. Realistic super-resolution requires both matching the target high-quality (HQ) image distribution and recovering semantically meaningful content. Existing few-step methods \cite{OMGSR,OSEDiff,TVT} commonly rely on adversarial regularization or variational score distillation (VSD)~\cite{Prolificdreamer}. Adversarial objectives provide direct supervision from real HQ images and are effective for distribution alignment, but they do not explicitly provide semantic guidance and may introduce unstable or locally implausible details. In contrast, VSD transfers knowledge from a pretrained diffusion teacher and offers rich semantic priors, yet its teacher-derived distributional gradient may not always coincide with the target HQ distribution \cite{TSD-SR}. Recent methods alleviate this issue by incorporating target-score matching \cite{TSD-SR} or combining distillation with adversarial objectives \cite{CODSR}, but distribution alignment and semantic refinement are still largely coupled within the same optimization process. We argue that these two objectives should instead be supervised by the sources most reliable for them: real HQ samples for distribution alignment and the pretrained diffusion teacher for semantic refinement.

\begin{figure*}[ht]	
    \centering
    \includegraphics[width=\textwidth]{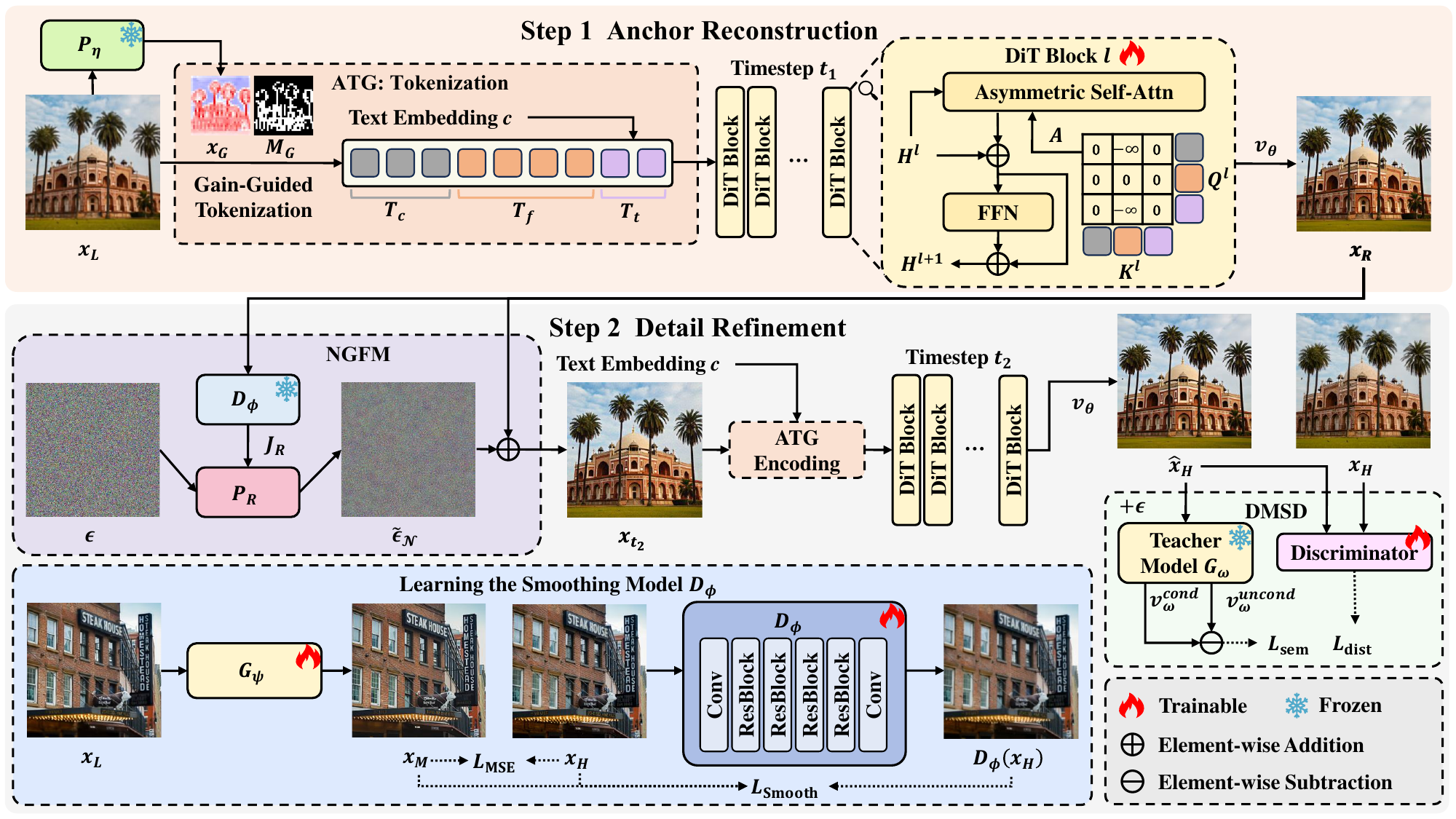}
    \caption{\textbf{Overview of NAGDiff.} 
    The two-step framework first reconstructs a faithful structural anchor and then performs null-space-guided detail refinement. 
    ATG retains coarse tokens throughout the image and adds fine tokens to regions with high predicted reconstruction gains, with asymmetric attention controlling cross-stream interactions. 
    NGFM approximately projects the re-noising 
    perturbations
    onto the local Jacobian null space of a pretrained smoothing operator before the second flow update. 
    %
    The operator is pretrained separately and remains frozen during both training and inference of NAGDiff.
    %
    %
    During training, DMSD combines adversarial supervision from real HQ images for distribution alignment with semantic guidance from a frozen diffusion teacher.
    The lower branch illustrates the pretraining of the smoothing operator.
    %
    }
    \label{fig:pipeline}
    \vspace{-5mm}
\end{figure*}

Based on these observations, we propose \textbf{NAGDiff}, 
a pixel-space diffusion framework with \textbf{N}ull-space guidance and \textbf{A}daptive token \textbf{G}ranularity for semantically consistent SISR.
Our contributions are summarized as follows:
\begin{itemize}

   \item We introduce Null-Space Guided Flow Matching, which constrains generative refinement to approximately observation-preserving directions defined by the local null space of a learned smoothing operator, enabling realistic detail reconstruction while maintaining structural consistency with the LQ input.

    \item We propose Adaptive Token Granularity, 
    which dynamically allocates fine tokens according to predicted reconstruction gains.
    This enables fine-grained pixel-space diffusion modeling without incurring the computational cost of uniformly fine tokenization.

    \item  We develop Distribution Matching and Semantic Distillation, which decouples HQ distribution alignment from teacher-guided semantic refinement and assigns each objective a dedicated source of supervision, improving the reliability of few-step generative optimization.

    \item Extensive experiments on real-world benchmarks demonstrate that 
    NAGDiff achieves favorable perceptual quality while preserving observation-supported structures compared with state-of-the-art diffusion-based SR methods.

\end{itemize}

\section{Related Work}

\noindent
\textbf{Latent-space diffusion methods.}
Pretrained text-to-image diffusion models~\cite{dhariwal2021diffusion,DDPM,mou2024t2i} provide powerful generative priors for SISR.
Multi-step methods, such as FaithDiff~\cite{FaithDiff} and DiT4SR~\cite{DiT4SR}, typically introduce additional conditioning branches or feature interactions to inject LQ information for controllable reconstruction.
However, starting from noise and performing iterative denoising incurs substantial computational overhead.
This motivates few-step approaches, which improve the fidelity--perception trade-off from two complementary perspectives.
One line strengthens LQ conditioning by directly incorporating the observation into restoration.
OSEDiff~\cite{OSEDiff} and PiSA-SR~\cite{PiSA-SR} adapt pretrained diffusion models through score distillation, with the latter employing dual LoRA branches to decouple pixel-level fidelity and semantic optimization, while TVT~\cite{TVT} reduces VAE compression to better retain fine structures.
HYPIR~\cite{HYPIR} initializes a restoration network from a pretrained diffusion model and adapts it through adversarial fine-tuning, enabling restoration in a single forward pass.
FluxSR~\cite{FluxSR} transfers pretrained generative priors to single-step SR through flow trajectory distillation, with TV-LPIPS and attention diversification losses to mitigate artifacts.
VOSR~\cite{VOSR} learns a vision-only SR model using input-derived visual semantic features and restoration-oriented guidance, supporting both multi-step inference and distilled one-step restoration.
StrSR~\cite{StrSR} employs dual encoders to extract spatial and semantic features from the LQ image, conditioning a one-step DiT restoration model.
Although effective at preserving observed structures, LQ conditioning alone offers limited guidance for recovering missing high-frequency details.
Another line focuses on activating generative priors through distribution alignment or re-noising.
OMGSR~\cite{OMGSR} introduces LQ latents at an intermediate timestep to improve compatibility with the pretrained prior, while GDPO-SR~\cite{GDPO-SR} uses group-relative preference optimization with region-aware rewards to improve reconstruction quality.
CODSR~\cite{CODSR} combines region-adaptive noise and spatially aligned text guidance for selective prior activation.
However, unconstrained re-noising can disturb content already supported by the observation.

\noindent
\textbf{Pixel-space diffusion methods.}
By operating directly in image space, pixel-space diffusion methods avoid  compression encoding and offer greater potential for faithful restoration.
GenDR-Pix~\cite{GenDR-Pix} replaces the VAE with pixel-(un)shuffle operations and adopts a multi-stage adversarial distillation strategy for efficient SISR.
PixelIR~\cite{PixelIR} separates faithful reconstruction from residual detail generation within a pixel-space flow-matching framework, followed by one-step distillation to accelerate inference.
Despite avoiding latent compression, Transformer-based pixel-space models still face a trade-off between representation granularity and computational efficiency~\cite{PixRestore,HyperDiT}.

\section{Proposed Method}

Given a low-quality image $\bm{x}_L$, our goal is to reconstruct a high-quality image $\widehat{\bm{x}}_H$ that contains realistic high-frequency details while remaining faithful to structures supported by the observation. We build NAGDiff as a two-step pixel-space diffusion framework that progressively performs \emph{faithful anchor reconstruction} and \emph{selective detail refinement}. The key idea is to control generative refinement along three complementary dimensions: \emph{representation granularity, perturbation direction, and optimization supervision}.
The overall architecture of NAGDiff is illustrated in \cref{fig:pipeline}.
The following subsections elaborate on the design of each component.

\subsection{Adaptive token granularity}
\label{sec:atg}
Adaptive Token Granularity (ATG) allocates fine tokens according to predicted regional reconstruction gains while retaining coarse tokens for global context.

\noindent\textbf{Gain-guided tokenization.}
Given $\bm{x}_L$, we employ a lightweight CNN $P_{\eta}$ to predict a reconstruction-gain map $\bm{x}_G=P_{\eta}(\bm{x}_L)$, estimating the expected benefit of fine over coarse tokenization for each non-overlapping $16\times16$ region $\Omega_i$. 
The predictor $P_{\eta}$ is trained with gain regression and ranking supervision derived from regional reconstruction-error differences between 
frozen coarse- and fine-tokenization models evaluated against paired HQ images.
Let $s_i=\bm{x}_G(i)$ denote the predicted gain for region $\Omega_i$, where $i=1,\ldots,N$. 
Given a selection ratio $\rho$, we select the $K=\operatorname{round}(\rho N)$ highest-scoring regions as $\mathcal{S}=\operatorname{TopK}(\{s_i\}_{i=1}^{N},K)$ and construct a binary mask $M_G$, where $M_G(i)=1$ for $i\in\mathcal{S}$ and $0$ otherwise. Here, $\operatorname{round}(\cdot)$ denotes nearest-integer rounding. Implementation details are provided in the supplementary material.

Importantly, ATG does not replace coarse tokens with fine ones. Instead, \emph{every region retains a coarse token}, which preserves a spatially complete global representation, while selected regions additionally introduce four fine tokens from their $8\times8$ subpatches. The coarse and fine token sequences are therefore:
\begin{equation}
\begin{aligned}
    T_c &= \big[E_{16}(\bm{x}_L^{(i)})\big]_{i=1}^{N},\\
    T_f &= \big[E_8(\bm{x}_L^{(i,j)})\big]_{i\in\mathcal{S},\,j=1,\ldots,4}.
\end{aligned}
\label{eq:atg_tokenization}
\end{equation}
where $\bm{x}_L^{(i)}$ denotes the LQ patch covering $\Omega_i$, $\bm{x}_L^{(i,j)}$ is its $j$-th subpatch, and $E_{16}$ and $E_8$ are the coarse- and fine-grained embedding operators, respectively.  Both are mapped to the same feature dimension.
We initialize $E_8$ from the pretrained coarse embedding operator $E_{16}$ through spatial weight adaptation pooling and assign rotary positional embeddings in a shared spatial coordinate system.

The input sequence of the DiT backbone is $H^0=[T_c;T_f;T_t]$, where $T_t$ denotes tokens projected from the text embedding $c$.
Since each selected region contributes four additional fine tokens while retaining its original coarse token, the image sequence contains $N+4K$ tokens.
In contrast, uniformly subdividing all $16\times16$ regions into $8\times8$ patches requires $4N$ image tokens. 
ATG therefore concentrates fine-grained computation on regions with greater predicted reconstruction gains, while retaining coarse representations throughout the image to preserve global context without the cost of uniformly fine tokenization.

\noindent\textbf{Asymmetric self-attention.}
The additional fine tokens form an auxiliary fine-grained stream whose spatial distribution changes with image content. 
Direct bidirectional interaction between this input-dependent stream and the spatially complete coarse stream may allow locally selected fine tokens to alter the global representation. 

We thus introduce asymmetric self-attention that allows fine tokens to absorb global structural and semantic context while preventing their updates from feeding back into the coarse and text streams.
For the token ordering $[T_c;T_f;T_t]$, coarse and text queries attend only to coarse and text keys, whereas fine queries attend to all token groups. 
At the $l$-th DiT block, the attention is written as
\begin{equation}
\begin{aligned}
    \operatorname{AsymAttn}(H^l)
    &=
    \operatorname{Softmax}\left(
    \frac{Q^l(K^l)^\top}{\sqrt{d_h}}+A
    \right)V^l,\\
    A
    &=
    \begin{bmatrix}
        0 & -\infty & 0\\
        0 & 0 & 0\\
        0 & -\infty & 0
    \end{bmatrix},
\end{aligned}
\label{eq:datg_asymmetric_attention}
\end{equation}
where $Q^l$, $K^l$, and $V^l$ are the query, key, and value projections, $d_h$ is the channel dimension of each attention head.
The block-wise attention mask $A$ is constructed such that connections from coarse or text queries to fine keys are suppressed, while fine queries remain able to access coarse, fine, and text tokens.

This asymmetric information flow serves two purposes. First, the spatially complete coarse stream remains a stable representation of global image structure independent of the adaptive token-selection pattern. Second, the fine stream can exploit both global image context and semantic information when reconstructing local high-frequency structures. The resulting representations are subsequently processed by the remaining DiT operations and projected back to the pixel space.

\begin{table*}[ht]
\centering
\fontsize{8}{7}\selectfont
\setlength{\tabcolsep}{2pt}
\renewcommand{\arraystretch}{1.05}
\caption{Quantitative comparisons with state-of-the-art diffusion-based SR methods on five real-world test datasets.
\emph{Base} denotes our baseline with uniformly coarse tokenization and adversarial supervision, without NGFM or semantic distillation (see \cref{sec:ablation}).
$\uparrow$ indicates higher is better, and $\downarrow$ indicates lower is better. The best and second-best reported results are highlighted in \textcolor{red}{\textbf{red}} and \textcolor{blue}{\textbf{blue}}, respectively.
}
\label{tab:quantitative_comparisons}
\vspace{-2mm}
\resizebox{\textwidth}{!}{%
\begin{tabular}{ll*{11}{c}}
\toprule

\multirow{2}{*}{Datasets}
& \multirow{2}{*}{Metrics}
& FaithDiff~\cite{FaithDiff}
& DiT4SR~\cite{DiT4SR}
& OSEDiff~\cite{OSEDiff}
& PiSA-SR~\cite{PiSA-SR}
& TVT~\cite{TVT}
& VOSR~\cite{VOSR}
& GDPO-SR~\cite{GDPO-SR}
& CODSR~\cite{CODSR}
& StrSR~\cite{StrSR}
& Base
& Ours \\

& &
{\footnotesize (SDXL)}
& {\footnotesize (SD3.5)}
& {\footnotesize (SD2.1)}
& {\footnotesize (SD2.1)}
& {\footnotesize (SD2.1)}
& {\footnotesize (From scratch)}
& {\footnotesize (SD2.1)}
& {\footnotesize (SD2.1)}
& {\footnotesize (Z-Image)}
& {\footnotesize (L2P)}
& {\footnotesize (L2P)} \\

\midrule
\multirow{7}{*}{RealSR}
& LPIPS$\downarrow$ & 0.2868 & 0.3195 & 0.2921 & 0.2672 & \textcolor{red}{\textbf{0.2597}} & 0.2869 & \textcolor{blue}{\textbf{0.2662}} & 0.2745 & 0.3130 & 0.3130 & 0.3175 \\
& DISTS$\downarrow$ & 0.2109 & 0.2260 & 0.2128 & 0.2044 & 0.2061 & 0.2127 & \textcolor{red}{\textbf{0.1976}} & \textcolor{blue}{\textbf{0.2001}} & 0.2359 & 0.2362 & 0.2363 \\
& FID$\downarrow$ & \textcolor{red}{\textbf{107.12}} & 120.21 & 123.57 & 124.14 & \textcolor{blue}{\textbf{109.90}} & 113.12 & 115.85 & 117.34 & 127.09 & 137.13 & 126.16 \\
& NIQE$\downarrow$ & 5.30 & 6.15 & 5.64 & 5.50 & 5.92 & 5.48 & 5.43 & \textcolor{blue}{\textbf{5.28}} & 6.59 & 5.63 & \textcolor{red}{\textbf{5.20}} \\
& MUSIQ$\uparrow$ & 68.59 & 67.81 & 69.09 & 70.15 & 69.89 & 71.06 & 69.24 & 70.48 & 66.13 & \textcolor{blue}{\textbf{71.41}} & \textcolor{red}{\textbf{71.64}} \\
& MANIQA$\uparrow$ & 0.6710 & 0.6584 & 0.6331 & 0.6552 & 0.6231 & 0.6520 & 0.6604 & \textcolor{blue}{\textbf{0.6727}} & 0.5958 & 0.6554 & \textcolor{red}{\textbf{0.6808}} \\
& CLIPIQA+$\uparrow$ & \textcolor{blue}{\textbf{0.5880}} & 0.5524 & 0.5532 & 0.5633 & 0.5481 & 0.5498 & 0.5645 & 0.5745 & 0.5090 & 0.5705 & \textcolor{red}{\textbf{0.6098}} \\

\midrule
\multirow{7}{*}{DrealSR}
& LPIPS$\downarrow$ & 0.3505 & 0.3768 & 0.2967 & 0.2960 & \textcolor{blue}{\textbf{0.2900}} & 0.3458 & \textcolor{red}{\textbf{0.2852}} & 0.2919 & 0.3350 & 0.3342 & 0.3458 \\
& DISTS$\downarrow$ & 0.2401 & 0.2454 & 0.2163 & 0.2169 & 0.2205 & 0.2381 & \textcolor{red}{\textbf{0.2106}} & \textcolor{blue}{\textbf{0.2115}} & 0.2378 & 0.2494 & 0.2485 \\
& FID$\downarrow$ & 150.88 & 154.20 & 135.58 & \textcolor{red}{\textbf{130.48}} & \textcolor{blue}{\textbf{134.21}} & 163.51 & 140.01 & 136.96 & 146.20 & 165.06 & 152.24 \\
& NIQE$\downarrow$ & 6.19 & 6.68 & 6.44 & 6.18 & 7.03 & 6.03 & 6.57 & \textcolor{blue}{\textbf{6.00}} & 7.16 & 6.54 & \textcolor{red}{\textbf{5.62}} \\
& MUSIQ$\uparrow$ & 66.07 & 65.10 & 64.68 & 66.11 & 65.56 & 66.39 & 65.50 & 67.11 & 61.02 & \textcolor{blue}{\textbf{68.88}} & \textcolor{red}{\textbf{68.95}} \\
& MANIQA$\uparrow$ & \textcolor{blue}{\textbf{0.6396}} & 0.6227 & 0.5895 & 0.6145 & 0.5776 & 0.6033 & 0.6163 & 0.6275 & 0.5569 & 0.6245 & \textcolor{red}{\textbf{0.6487}} \\
& CLIPIQA+$\uparrow$ & 0.5680 & 0.5536 & 0.5188 & 0.5288 & 0.5224 & 0.5317 & 0.5350 & 0.5576 & 0.4736 & \textcolor{blue}{\textbf{0.5702}} & \textcolor{red}{\textbf{0.5860}} \\

\midrule
\multirow{7}{*}{ScreenSR}
& LPIPS$\downarrow$ & 0.2109 & 0.2563 & 0.2303 & \textcolor{blue}{\textbf{0.1951}} & \textcolor{red}{\textbf{0.1849}} & 0.2183 & 0.2248 & 0.2124 & 0.2529 & 0.2490 & 0.2311 \\
& DISTS$\downarrow$ & \textcolor{blue}{\textbf{0.1377}} & 0.1588 & 0.1527 & 0.1385 & \textcolor{red}{\textbf{0.1273}} & 0.1382 & 0.1454 & 0.1421 & 0.1614 & 0.1684 & 0.1504 \\
& FID$\downarrow$ & \textcolor{red}{\textbf{59.93}} & 76.10 & 74.96 & 63.63 & \textcolor{blue}{\textbf{60.26}} & 61.45 & 68.68 & 68.53 & 80.12 & 86.70 & 78.18 \\
& NIQE$\downarrow$ & \textcolor{red}{\textbf{3.98}} & 4.27 & 4.08 & 4.22 & 4.91 & 4.40 & 4.08 & \textcolor{blue}{\textbf{4.04}} & 5.69 & 4.53 & 4.28 \\
& MUSIQ$\uparrow$ & 70.95 & 71.38 & 71.43 & 72.81 & 72.73 & 72.96 & 72.18 & 72.53 & 71.51 & \textcolor{blue}{\textbf{73.39}} & \textcolor{red}{\textbf{73.78}} \\
& MANIQA$\uparrow$ & 0.7107 & 0.7107 & 0.6825 & \textcolor{red}{\textbf{0.7296}} & 0.6902 & 0.7141 & 0.7145 & 0.7171 & 0.6572 & 0.7028 & \textcolor{blue}{\textbf{0.7267}} \\
& CLIPIQA+$\uparrow$ & 0.6461 & 0.6373 & 0.6307 & \textcolor{blue}{\textbf{0.6560}} & 0.6433 & 0.6247 & 0.6423 & 0.6526 & 0.5874 & 0.6151 & \textcolor{red}{\textbf{0.6574}} \\

\midrule
\multirow{4}{*}{RealPhoto60}
& NIQE$\downarrow$ & 4.15 & \textcolor{blue}{\textbf{3.21}} & 3.73 & 3.55 & 4.64 & 5.01 & 3.62 & 3.42 & 4.16 & 3.41 & \textcolor{red}{\textbf{3.08}} \\
& MUSIQ$\uparrow$ & 71.64 & 73.50 & 70.46 & 72.13 & 70.63 & 63.50 & 71.97 & 72.66 & 70.64 & \textcolor{blue}{\textbf{73.76}} & \textcolor{red}{\textbf{74.62}} \\
& MANIQA$\uparrow$ & \textcolor{blue}{\textbf{0.6576}} & 0.6561 & 0.5990 & 0.6259 & 0.5877 & 0.4734 & 0.6341 & 0.6258 & 0.6029 & 0.6400 & \textcolor{red}{\textbf{0.6729}} \\
& CLIPIQA+$\uparrow$ & 0.5655 & \textcolor{blue}{\textbf{0.6262}} & 0.5724 & 0.5701 & 0.5729 & 0.4760 & 0.5795 & 0.5999 & 0.5531 & 0.6192 & \textcolor{red}{\textbf{0.6380}} \\

\midrule
\multirow{4}{*}{MobileSR-278}
& NIQE$\downarrow$ & 5.14 & 4.75 & 4.65 & 4.71 & 5.42 & 4.50 & 5.07 & 4.58 & \textcolor{red}{\textbf{3.96}} & 4.51 & \textcolor{blue}{\textbf{3.98}} \\
& MUSIQ$\uparrow$ & 64.45 & 64.51 & 69.65 & 69.35 & 69.17 & 68.96 & 68.59 & 69.59 & 64.81 & \textcolor{blue}{\textbf{71.72}} & \textcolor{red}{\textbf{71.86}} \\
& MANIQA$\uparrow$ & 0.6001 & 0.6157 & 0.6092 & 0.6246 & 0.5930 & 0.6128 & 0.6198 & \textcolor{blue}{\textbf{0.6381}} & 0.6086 & 0.6306 & \textcolor{red}{\textbf{0.6644}} \\
& CLIPIQA+$\uparrow$ & 0.4884 & 0.5149 & 0.5549 & 0.5462 & 0.5314 & 0.5019 & 0.5332 & 0.5488 & 0.4432 & \textcolor{blue}{\textbf{0.5655}} & \textcolor{red}{\textbf{0.5805}} \\

\bottomrule
\end{tabular}%
}
\vspace{-6mm}
\end{table*}

\subsection{Null-space guided flow matching} 
\label{sec:ngfm}

ATG improves fine-grained representation, but the generative trajectory must still be constrained to prevent newly generated details from modifying reliable image structures. We introduce Null-space Guided Flow Matching (NGFM), which decomposes restoration into faithful anchor reconstruction and observation-preserving detail refinement.

\noindent\textbf{Learning an observation-preserving operator.}
We learn a differentiable operator $D_\phi$ that suppresses observation-ambiguous variations while retaining image structures supported by the LQ input. To construct such an operator, we first train an auxiliary reconstruction model $G_\psi$ using paired LQ-HQ images, 
producing $\bm{x}_M=G_\psi(\bm{x}_L,t,c)=\bm{x}_L-\sigma_t v_\psi(\bm{x}_L,t,c)$, where $v_\psi$ denotes its velocity predictor and $\sigma_t$ is a hyperparameter associated with timestep $t$.
Under squared-error regression, an ideally optimized estimator approaches the conditional mean of the target distribution. Since highly ambiguous high-frequency details vary among plausible HQ solutions, they tend to be attenuated by such regression, whereas structures consistently supported by the observation are retained. We therefore use $\bm{x}_M$ as a reference for learning the observation-preserving operator.
Specifically, $D_\phi$ is optimized with
\begin{equation}
\begin{aligned}
    &\mathcal{L}_{\mathrm{smooth}}
    = \mathbb{E}_{\bm{x}_L,\bm{x}_H}\big[
    \|D_\phi(\bm{x}_H)-\bm{x}_M\|_2^2 \\
    &\quad {}+\|D_\phi(\bm{x}_M)-\bm{x}_M\|_2^2
    +\lambda_a\|D_\phi(\bm{x}_H)-\bm{x}_H\|_2^2
    \big].
\end{aligned}
\label{eq:smoothing_loss}
\end{equation}
Here, the first term on the right-hand side encourages $D\phi$ to map HQ images toward their observation-supported references, the second term promotes fixed-point consistency on $\bm{x}_M$, while the third term prevents the learned operator from degenerating into an excessively aggressive smoothing function that may remove reliable structures, with $\lambda_a=0.5$. 
After this stage, $D_\phi$ is frozen and used only to determine locally observation-sensitive perturbation directions.

\noindent\textbf{Local null-space interpretation.}
%
Starting from the faithful anchor 
$\bm{x}_R=\bm{x}_L-\sigma_{t_1}v_\theta(\bm{x}_L,t_1,c)$ obtained by the first flow update, where $v_\theta$ denotes the velocity predictor of the generator $G_\theta$, 
consider a small perturbation $\bm{\delta}$. A first-order expansion of $D_\phi$ gives
\begin{equation}
    D_\phi(\bm{x}_R+\bm{\delta})
    =
    D_\phi(\bm{x}_R)+J_R\bm{\delta}
    +\mathcal{O}(\|\bm{\delta}\|_2^2),
    \label{eq:ngfm_linearization}
\end{equation}
where  $J_R=\left.\partial D_\phi(\bm{x})/\partial\bm{x}\right|_{\bm{x}=\bm{x}_R}$ is the Jacobian of $D_\phi$ at the anchor $\bm{x}_R$.
When $\bm{\delta}\in\ker(J_R)$, where $\ker(J_R)=\{\bm{\delta}\mid J_R\bm{\delta}=0\}$, the learned observation remains unchanged to first order, $D_\phi(\bm{x}_R+\bm{\delta}) \approx D_\phi(\bm{x}_R)$.

This provides the key intuition behind NGFM. The null space does not determine what details should be generated; instead, it characterizes local directions along which the generative prior can modify the reconstruction while minimally affecting information captured by the observation-preserving operator.

\noindent\textbf{Approximate null-space projection.}
Let $\bm{\epsilon}\sim\mathcal{N}(0,I)$ denote Gaussian noise.
To isolate its observation-sensitive component, we project it onto $\operatorname{range}(J_R^\top)$, the orthogonal complement of $\ker(J_R)$ in $\mathbb{R}^{n}$.
The corresponding orthogonal projector onto this complement is $J_R^\dagger J_R$, where $J_R^\dagger$ denotes the Moore--Penrose pseudoinverse.
The orthogonal projection of $\bm{\epsilon}$ onto the Jacobian null space is therefore $(I-J_R^\dagger J_R)\bm{\epsilon}$.
Explicitly forming the Jacobian or its pseudoinverse is computationally prohibitive. We thus estimate the observation-sensitive component $\bm{q}$ implicitly by solving 
$J_R^\top J_R\bm{q}=J_R^\top J_R\bm{\epsilon}$.

Starting from zero, we perform a small number of conjugate-gradient iterations using Jacobian-vector and vector-Jacobian products obtained through automatic differentiation. Let $\bm{q}^{(m)}$ denote the approximation after (m) iterations. The projected perturbation is then
\begin{equation}
    \widetilde{\bm{\epsilon}}_{\mathcal N}
    =\bm{\epsilon}-\bm{q}^{(m)}
    \approx
    (I-J_R^\dagger J_R)\bm{\epsilon}
    =P_R\bm{\epsilon},
    \label{eq:ngfm_approx_projection}
\end{equation}
where $P_R$ is the orthogonal projector onto $\ker(J_R)$.
Rather than computing an exact pseudoinverse, the truncated solver progressively removes dominant observation-sensitive components from the perturbation while maintaining low computational overhead.
More details are provided in the supplemental material.

\begin{figure*}[t]
\centering
\captionsetup{font=small}

\begin{subfigure}[t]{0.345\textwidth} 
  \vspace{0pt}
  \centering
  \includegraphics[width=\linewidth]{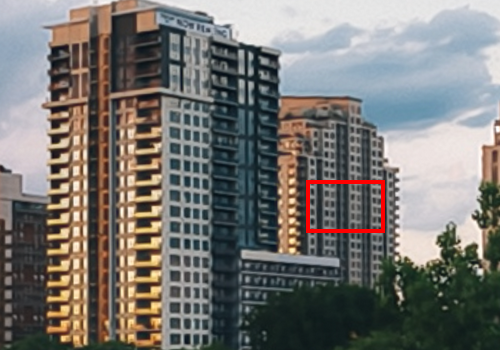}
  \vspace{-12pt}\caption*{\small LQ image from ScreenSR~\cite{VOSR}}
\end{subfigure}
\hfill
\begin{subfigure}[t]{0.65\textwidth} 
  \vspace{0pt}
  \centering
  \begin{subfigure}[t]{0.245\linewidth}
    \centering\includegraphics[width=\linewidth]{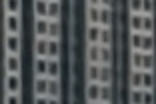}
    \vspace{-12pt}\caption*{\small(a1) LQ patch}
  \end{subfigure}\hfill
  \begin{subfigure}[t]{0.245\linewidth}
    \centering\includegraphics[width=\linewidth]{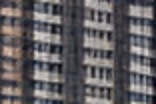}
    \vspace{-12pt}\caption*{\small(b1) OSEDiff~\cite{OSEDiff}}
  \end{subfigure}\hfill
  \begin{subfigure}[t]{0.245\linewidth}
    \centering\includegraphics[width=\linewidth]{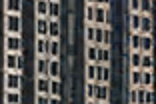}
    \vspace{-12pt}\caption*{\small(c1) PiSA-SR~\cite{PiSA-SR}}
  \end{subfigure}\hfill
  \begin{subfigure}[t]{0.245\linewidth}
    \centering\includegraphics[width=\linewidth]{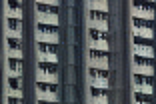}
    \vspace{-12pt}\caption*{\small(d1) TVT~\cite{TVT}}
  \end{subfigure}
  \vspace{0.5pt}

  \begin{subfigure}[t]{0.245\linewidth}
    \centering\includegraphics[width=\linewidth]{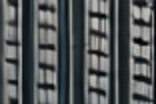}
    \vspace{-12pt}\caption*{\small(e1) VOSR~\cite{VOSR}}
  \end{subfigure}\hfill
  \begin{subfigure}[t]{0.245\linewidth}
    \centering\includegraphics[width=\linewidth]{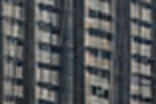}
    \vspace{-12pt}\caption*{\small(f1) GDPO-SR~\cite{GDPO-SR}}
  \end{subfigure}\hfill
  \begin{subfigure}[t]{0.245\linewidth}
    \centering\includegraphics[width=\linewidth]{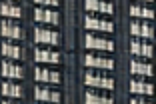}
    \vspace{-12pt}\caption*{\small(g1) CODSR~\cite{CODSR}}
  \end{subfigure}
  \begin{subfigure}[t]{0.245\linewidth}
    \centering\includegraphics[width=\linewidth]{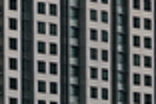}
    \vspace{-12pt}\caption*{\small(h1) Ours}
  \end{subfigure}
\end{subfigure}

\vspace{1pt} 

\begin{subfigure}[t]{0.345\textwidth} 
  \vspace{0pt}
  \centering
  \includegraphics[width=\linewidth]{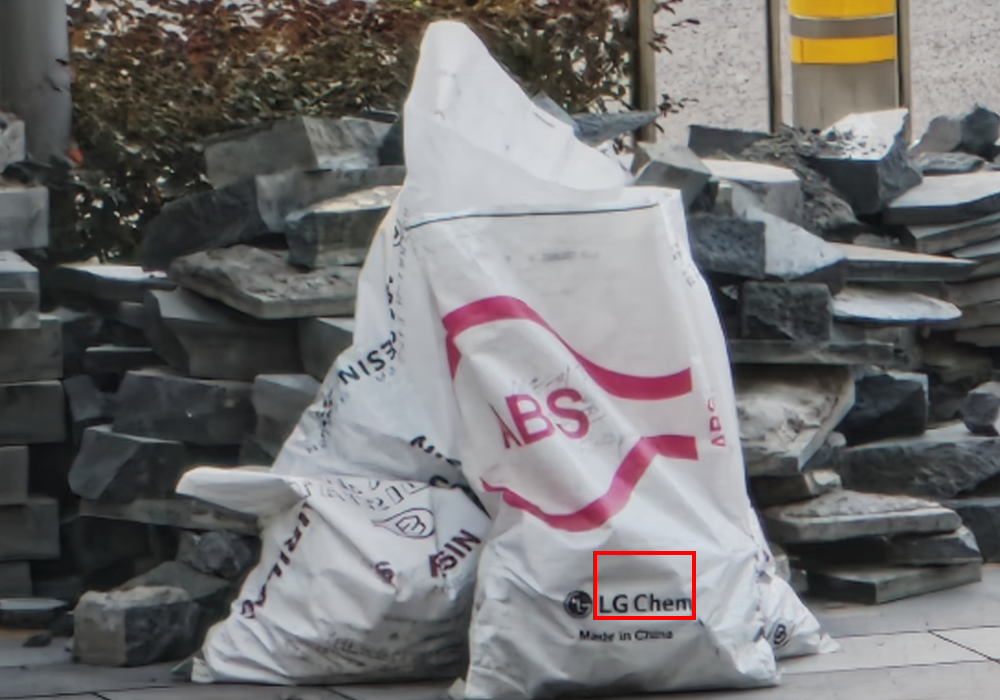}
  \vspace{-12pt}\caption*{\small LQ image from MobileSR-278}
\end{subfigure}
\hfill
\begin{subfigure}[t]{0.65\textwidth} 
  \vspace{0pt}
  \centering
  \begin{subfigure}[t]{0.245\linewidth}
    \centering\includegraphics[width=\linewidth]{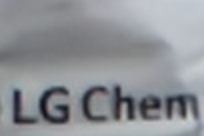}
    \vspace{-12pt}\caption*{\small(a2) LQ patch}
  \end{subfigure}\hfill
  \begin{subfigure}[t]{0.245\linewidth}
    \centering\includegraphics[width=\linewidth]{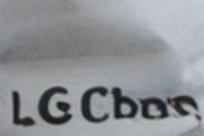}
    \vspace{-12pt}\caption*{\small(b2) FaithDiff~\cite{FaithDiff}}
  \end{subfigure}\hfill
  \begin{subfigure}[t]{0.245\linewidth}
    \centering\includegraphics[width=\linewidth]{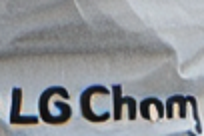}
    \vspace{-12pt}\caption*{\small(c2) DiT4SR~\cite{DiT4SR}}
  \end{subfigure}\hfill
  \begin{subfigure}[t]{0.245\linewidth}
    \centering\includegraphics[width=\linewidth]{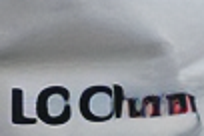}
    \vspace{-12pt}\caption*{\small(d2) OSEDiff~\cite{OSEDiff}}
  \end{subfigure}

  \vspace{0.5pt}

  \begin{subfigure}[t]{0.245\linewidth}
    \centering\includegraphics[width=\linewidth]{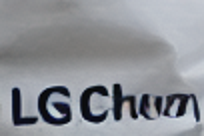}
    \vspace{-12pt}\caption*{\small(e2) TVT~\cite{TVT}}
  \end{subfigure}\hfill
  \begin{subfigure}[t]{0.245\linewidth}
    \centering\includegraphics[width=\linewidth]{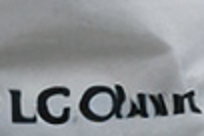}
    \vspace{-12pt}\caption*{\small(f2) GDPO-SR~\cite{GDPO-SR}}
  \end{subfigure}\hfill
  \begin{subfigure}[t]{0.245\linewidth}
    \centering\includegraphics[width=\linewidth]{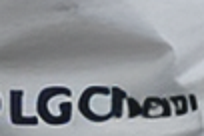}
    \vspace{-12pt}\caption*{\small(g2) CODSR~\cite{CODSR}}
  \end{subfigure}
  \begin{subfigure}[t]{0.245\linewidth}
    \centering\includegraphics[width=\linewidth]{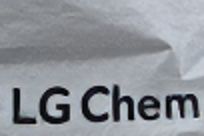}
    \vspace{-12pt}\caption*{\small(h2) Ours}
  \end{subfigure}
\end{subfigure}
\vspace{-2mm}

\caption{
Qualitative comparisons of different methods on the ScreenSR~\cite{VOSR} dataset and MobileSR-278 dataset. 
%
%
Compared to competing approaches, our method more faithfully reconstructs regular structures and restores text content consistent with the input observation.
%
}
\label{fig: qual_comp_1}
\vspace{-6mm}
\end{figure*}

\noindent\textbf{Detail refinement.}
We inject the projected perturbation around the anchor,
\begin{equation}
    \bm{x}_{t_2}
    =\bm{x}_R+\sigma_{t_2}\widetilde{\bm{\epsilon}}_{\mathcal N},
    \label{eq:ngfm_forward}
\end{equation}
and perform the second flow update as $\widehat{\bm{x}}_H=\bm{x}_{t_2}-\sigma_{t_2}v_\theta(\bm{x}_{t_2},t_2,c)$, 
with $\sigma_{t_2}\in(0,\sigma_{t_1})$.
Because $\widetilde{\bm{\epsilon}}_{\mathcal N}$ approximately preserves the output of $D\phi$ to first order, the second step can exploit the pretrained generative prior to recover ambiguous details while reducing unintended modifications to observation-supported structures.

\subsection{Distribution--semantic optimization}
\label{sec:dmso}

NGFM constrains where generative refinement can occur, but realistic reconstruction further requires suitable optimization signals. In particular, two different objectives must be considered: the reconstructed samples should match the distribution of real HQ images, while ambiguous details should remain semantically meaningful.

Specifically, the VSD gradient can be decomposed into a distribution-matching component driven by $v_\omega^{\mathrm{cond}}-v_{\omega'}^{\mathrm{cond}}$ and a semantic-distillation component driven by $(\lambda_{\mathrm{cfg}}-1)(v_\omega^{\mathrm{cond}}-v_\omega^{\mathrm{uncond}})$~\cite{DecoupledDMD}, where $\omega$ and $\omega'$ parameterize the frozen teacher and fine-tuned diffusion model, respectively, and $\lambda_{\mathrm{cfg}}$ is the guidance scale.

Rather than relying on the teacher for both objectives, we assign each role to the source that provides more direct supervision for restoration. For \textbf{distribution matching}, real HQ images provide the most direct target distribution. We therefore replace the teacher-induced distribution component with an adversarial objective $\mathcal{L}_{\mathrm{dist}}$, whose discriminator distinguishes reconstructed images $\widehat{\bm{x}}_H$ from real HQ samples $\bm{x}_H$.
This grounds distribution alignment directly in the target data rather than an auxiliary diffusion model's estimate of the output distribution.
For \textbf{semantic refinement}, the frozen teacher $G_\omega$ predicts conditional and unconditional velocities, $v_\omega^{\mathrm{cond}}$ and $v_\omega^{\mathrm{uncond}}$, from the same perturbed reconstruction.
Their difference captures the teacher's response to semantic conditioning and guides the refinement of ambiguous details through a normalized semantic-distillation objective $\mathcal{L}_{\mathrm{sem}}$, which guides the reconstruction of observation-ambiguous details. 
We restrict the corresponding perturbation range to noise levels no larger than that used in the second refinement step so that semantic supervision remains focused on the local reconstruction regime relevant to the final output.

%
The resulting DMSD objective is
\begin{equation}
    \mathcal{L}_{\mathrm{DMSD}}
    =
    \lambda_{\mathrm{dist}}\mathcal{L}_{\mathrm{dist}}
    +
    \lambda_{\mathrm{sem}}\mathcal{L}_{\mathrm{sem}},
    \label{eq:dmsd}
\end{equation}
where $\lambda_{\mathrm{dist}}$ and $\lambda_{\mathrm{sem}}$ control the contributions of the two terms.
Specifically, we adopt the adversarial objective of OMGSR~\cite{OMGSR} for $\mathcal{L}_{\mathrm{dist}}$ and establish the equivalence between $\mathcal{L}_{\mathrm{sem}}$ and the classifier score distillation (CSD) objective in PiSA-SR~\cite{PiSA-SR}.
We train the generator by minimizing this objective together with the reconstruction loss.
%
The proof of this equivalence and the complete training objective are provided in the supplementary material.

The discriminator and frozen teacher are required only during training. At inference time, NAGDiff performs anchor reconstruction followed by null-space-guided detail refinement using the pixel-space generator.

Through this formulation, the three components play complementary roles. ATG concentrates representation capacity on spatially demanding regions, NGFM restricts generative variation to approximately observation-preserving directions, and DMSD provides dedicated supervision for distribution realism and semantic refinement. Their combination enables efficient generative super-resolution while maintaining 
consistency with the observed image structure.

\begin{figure*}[!t]
  \centering
  \begingroup
  \setlength{\tabcolsep}{2pt}
  \captionsetup[subfigure]{
    font=small,
    skip=2pt,
    belowskip=0pt,
    justification=centering,
    singlelinecheck=false
  }

  \begin{tabular}{@{}cccccc@{}}

    \begin{subfigure}[t]{\dimexpr(\textwidth-10\tabcolsep)*10/60\relax}
      \vspace{0pt}
      \centering
      \includegraphics[width=\linewidth]{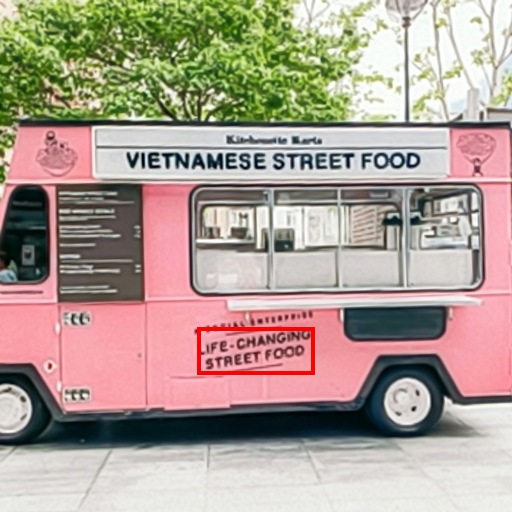}
      \caption*{LQ image}
    \end{subfigure}
    &
    \begin{subfigure}[t]{\dimexpr(\textwidth-10\tabcolsep)*10/60\relax}
      \vspace{0pt}
      \centering
      \includegraphics[width=\linewidth]{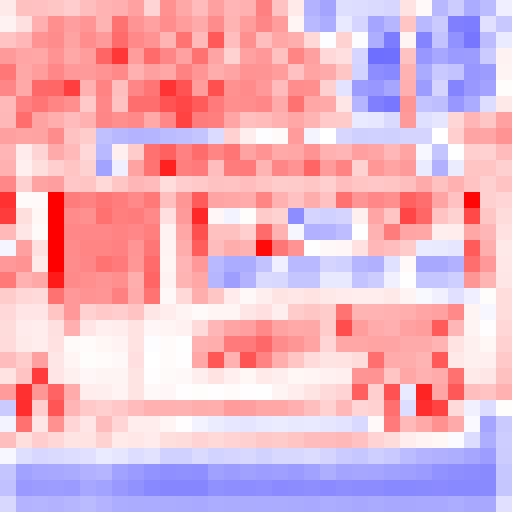}
      \caption*{$x_G$}
    \end{subfigure}
    &
    \begin{subfigure}[t]{\dimexpr(\textwidth-10\tabcolsep)*10/60\relax}
      \vspace{0pt}
      \centering
      \includegraphics[width=\linewidth]{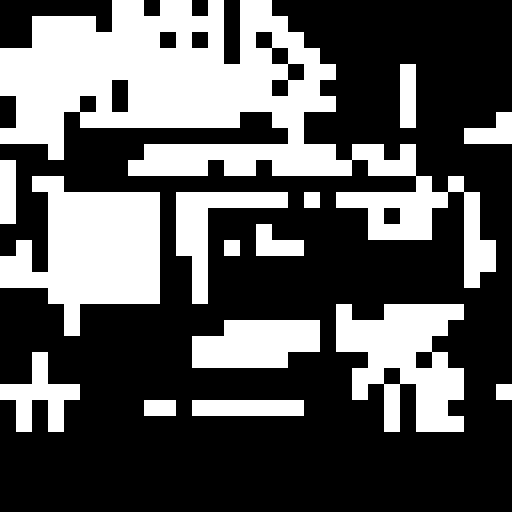}
      \caption*{$M_G (\rho=0.35)$ }
    \end{subfigure}
    &
    \begin{subfigure}[t]{\dimexpr(\textwidth-10\tabcolsep)*10/60\relax}
      \vspace{0pt}
      \centering
      \includegraphics[width=\linewidth]{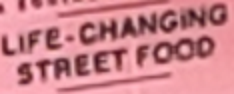}
      \caption*{LQ patch}

      \vspace{1.5pt}
      \includegraphics[width=\linewidth]{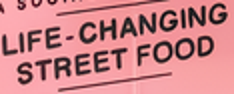}
      \caption*{HQ patch}
    \end{subfigure}
    &
    \begin{subfigure}[t]{\dimexpr(\textwidth-10\tabcolsep)*10/60\relax}
      \vspace{0pt}
      \centering
      \includegraphics[width=\linewidth]{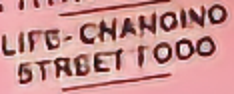}
      \caption*{$\text{Base}$}

      \vspace{1.5pt}
      \includegraphics[width=\linewidth]{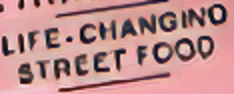}
      \caption*{$\text{Base}_{\text{w/ GAG}}$}
    \end{subfigure}
    &
    \begin{subfigure}[t]{\dimexpr(\textwidth-10\tabcolsep)*10/60\relax}
      \vspace{0pt}
      \centering
      \includegraphics[width=\linewidth]{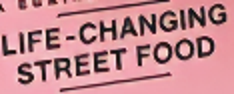}
      \caption*{$\text{Base}_{\text{w/ fine}}$}

      \vspace{1.5pt}
      \includegraphics[width=\linewidth]{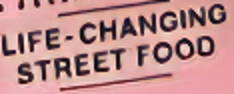}
      \caption*{$\text{Base}_{\text{w/ ATG}}$}
    \end{subfigure}

  \end{tabular}
  \endgroup

  \vspace{-3mm}
  \caption{
    Visual comparison of different token granularity strategies on the ScreenSR~\cite{VOSR} benchmark.
    Compared with $\text{Base}$ and $\text{Base}_{\text{w/ GAG}}$, $\text{Base}_{\text{w/ ATG}}$ restores clearer text with better-defined character boundaries and fewer local distortions.
  }
  \label{fig:ablation_atg}
  \vspace{-6mm}
\end{figure*}
\section{Experimental Results}

\subsection{Experimental settings}
\textbf{Training datasets.}
We construct our training set using LSDIR~\cite{li2023lsdir}.
We generate paired LQ images by applying the Real-ESRGAN degradation pipeline~\cite{Real-esrgan} to the HQ images.

\noindent
\textbf{Testing datasets.}
We evaluate our method on four real-world benchmarks: RealSR~\cite{RealSR}, DrealSR~\cite{DrealSR}, RealPhoto60~\cite{SUPIR}, and ScreenSR~\cite{VOSR}.
In addition, we collect MobileSR-278, a set of 278 unpaired real-world photographs captured using an OPPO Find X9 Ultra smartphone, with resolutions of at least $1024\times1024$ and diverse content including text, architecture, and natural landscapes.

\noindent 
\textbf{Compared methods.}
We compare our method with representative diffusion-based super-resolution approaches, including FaithDiff~\cite{FaithDiff}, DiT4SR~\cite{DiT4SR}, OSEDiff~\cite{OSEDiff}, TVT~\cite{TVT}, PiSA-SR~\cite{PiSA-SR},
VOSR~\cite{VOSR}, GDPO-SR~\cite{GDPO-SR}, 
CODSR~\cite{CODSR}, and StrSR~\cite{StrSR}.
%
For a fair comparison, we use publicly released implementations and pretrained models.
We exclude GenDR-Pix~\cite{GenDR-Pix} and PixelIR~\cite{PixelIR} due to the lack of publicly available official implementations.

\noindent
\textbf{Evaluation metrics.}
We evaluate image quality using full-reference and no-reference metrics.
%
%
LPIPS~\cite{zhang2018unreasonable} and DISTS~\cite{ding2020image} measure perceptual similarity, while FID~\cite{heusel2017gans} assesses distributional alignment.
For no-reference assessment, we report NIQE~\cite{zhang2015feature}, MUSIQ~\cite{ke2021musiq}, MANIQA-PIPAL~\cite{yang2022maniqa}, and CLIPIQA+~\cite{wang2023exploring}.

\noindent
\textbf{Implementation details.}
\label{sec:implementation_details}
NAGDiff is initialized from the pretrained L2P model~\cite{L2P}.
We optimize LoRA adapters~\cite{LoRA} within the DiT backbone, with the LoRA rank set to $64$.
We use LLaVA~\cite{LLaVA} to generate textual descriptions for each training image and an empty prompt during inference.
During training, we randomly sample the region-selection ratio $\rho$ within $[0.15,0.35]$ to vary the fine-token budget,
while fixing $\rho=0.35$ at inference.
For semantic distillation in DMSD, we apply classifier-free guidance (CFG)~\cite{CSD} with a guidance scale of $2$.
We train for $4$K iterations on four NVIDIA A800 GPUs with a batch size of $8$, using AdamW with a learning rate of $5\times10^{-5}$.
%

\begin{table}[!t]
\caption{Effectiveness of each module in our proposed network. All variants retain adversarial supervision, and TGSD denotes the teacher-guided semantic distillation term in DMSD. All methods are trained using the same settings.
}
\vspace{-3mm}
\centering
\resizebox{1.0\columnwidth}{!}{%
\begin{tabular}{lccccccc}
\toprule
& \multirow{2}{*}{ATG}
& \multirow{2}{*}{NGFM}
& \multirow{2}{*}{TGSD}
& \multicolumn{4}{c}{ScreenSR~\cite{VOSR}} \\
\cmidrule(lr){5-8}
& & & & DISTS$\downarrow$ & FID$\downarrow$
& NIQE$\downarrow$ & MANIQA$\uparrow$ \\
\midrule
$\text{Base}$
& \XSolidBrush & \XSolidBrush & \XSolidBrush
& 0.1684 & 86.70 & 4.53 & 0.7028 \\
$\text{Base}_{\text{w/ ATG}}$
& \Checkmark & \XSolidBrush & \XSolidBrush
& 0.1566 & 81.86 & 4.57 & 0.7204 \\
$\text{Base}_{\text{w/ NGFM}}$
& \XSolidBrush & \Checkmark & \XSolidBrush
& 0.1563 & 80.62 & 4.33 & 0.7012 \\
$\text{Base}_{\text{w/ ATG\&NGFM}}$
& \Checkmark & \Checkmark & \XSolidBrush
& 0.1536 & 78.46 & 4.37 & 0.7239 \\
$\text{Ours}$
& \Checkmark & \Checkmark & \Checkmark
& \textbf{0.1504} & \textbf{78.18}
& \textbf{4.28} & \textbf{0.7267} \\
\bottomrule
\end{tabular}%
}
\vspace{-6mm}
\label{tab:ablation_total}
\end{table}

\subsection{Comparisons with the state of the art}
\noindent\textbf{Quantitative comparisons.}
We compare NAGDiff with state-of-the-art diffusion-based methods in ~\cref{tab:quantitative_comparisons}.
Across RealSR, DRealSR, RealPhoto60, and MobileSR-278, NAGDiff performs best in terms of MUSIQ, MANIQA, and CLIPIQA+ scores, together with the lowest NIQE on the first three datasets, demonstrating its strong perceptual restoration capability.
In particular, it outperforms the best competing results by $0.58$--$2.21$ in MUSIQ and 
$0.0118$--$0.0256$
in CLIPIQA+ across these datasets.
Despite these gains, NAGDiff performs less favorably on reference-based metrics than a few competing methods, reflecting a trade-off between perceptual quality and reference similarity.

\noindent\textbf{Qualitative results.}
\Cref{fig: qual_comp_1} presents visual comparisons on the ScreenSR~\cite{VOSR} and MobileSR-278 benchmarks.
For the building example from ScreenSR, OSEDiff~\cite{OSEDiff}, VOSR~\cite{VOSR}, and GDPO-SR~\cite{GDPO-SR} produce blurred or overly smooth window structures, while PiSA-SR~\cite{PiSA-SR}, TVT~\cite{TVT}, and CODSR~\cite{CODSR} introduce irregular window shapes or spurious textures.
In contrast, our method reconstructs clearer window boundaries and more regular spatial arrangements consistent with the LQ observation.
For the text example from MobileSR-278, FaithDiff~\cite{FaithDiff}, DiT4SR~\cite{DiT4SR}, TVT~\cite{TVT}, and GDPO-SR~\cite{GDPO-SR} produce distorted or merged characters, while OSEDiff~\cite{OSEDiff} introduces color artifacts around the lettering.
Our method restores more legible text with well-defined character shapes.
These results demonstrate that NAGDiff recovers fine details while preserving structures and content supported by the LQ input.

\begin{table}[!t]
  \centering
  \caption{
  Effectiveness of ATG, including gain-guided adaptive granularity (GAG), asymmetric self-attention (ASA), and coarse-token retention (CR).
  Adaptive variants use $\rho=0.35$, and all variants share the same training settings.
  %
  Single-step DiT latency is measured on an A800 GPU with $512\times512$ inputs.
  The best and second-best scores are highlighted in \textcolor{red}{\textbf{red}} and \textcolor{blue}{\textbf{blue}}, respectively.
  }
  \label{tab:ablation_atg}
  \vspace{-3mm}
  \resizebox{\linewidth}{!}{%
  \begin{tabular}{@{}lcccccccc@{}}
    \toprule
    & \multirow{2}{*}{GAG}
    & \multirow{2}{*}{ASA}
    & \multirow{2}{*}{CR}
    & \multicolumn{4}{c}{ScreenSR~\cite{VOSR}}
    & \multirow{2}{*}{\shortstack{DiT Latency\\(s/step)}} \\
    \cmidrule(lr){5-8}
    & & & &
    LPIPS$\downarrow$ & DISTS$\downarrow$ &
    FID$\downarrow$ & CLIPIQA+$\uparrow$ & \\
    \midrule
    $\text{Base}$
    & \XSolidBrush & \XSolidBrush & \Checkmark
    & 0.2490 & 0.1684 & 86.70 & 0.6151 & 0.10 \\
    $\text{Base}_{\text{w/ fine}}$
    & \XSolidBrush & \XSolidBrush & \XSolidBrush
    & \textcolor{red}{\textbf{0.2137}}
    & \textcolor{red}{\textbf{0.1503}}
    & \textcolor{red}{\textbf{72.73}}
    & \textcolor{red}{\textbf{0.6977}} & 0.43 \\
    $\text{Base}_{\text{w/ GAG}}$
    & \Checkmark & \XSolidBrush & \Checkmark
    & 0.2492 & 0.1621 & 88.18 & 0.6545 & 0.22 \\
    $\text{Base}_{\text{w/ ATG\& w/o CR}}$
    & \Checkmark & \Checkmark & \XSolidBrush
    & 0.2542 & 0.1623 & 88.61 & 0.6654 & 0.20 \\
    $\text{Base}_{\text{w/ ATG}}$
    & \Checkmark & \Checkmark & \Checkmark
    & \textcolor{blue}{\textbf{0.2357}}
    & \textcolor{blue}{\textbf{0.1566}}
    & \textcolor{blue}{\textbf{81.86}}
    & \textcolor{blue}{\textbf{0.6786}} & 0.24 \\
    \bottomrule
  \end{tabular}%
  }
  \vspace{-6mm}
\end{table}

\subsection{Ablation studies and analysis}
\label{sec:ablation}
\noindent
\textbf{Overall component effectiveness.}
\Cref{tab:ablation_total} compares \emph{Base}, which uses uniformly coarse tokenization and adversarial supervision without NGFM or semantic distillation, with variants incorporating ATG or NGFM, their combination, and the full model with DMSD.
The full model achieves the best scores across all four reported metrics. Individual additions yield different trade-offs: relative to \emph{Base}, ATG improves DISTS, FID, and MANIQA but slightly increases NIQE, whereas NGFM improves DISTS, FID, and NIQE with a slight decrease in MANIQA. Combining ATG and NGFM improves all four metrics over ATG alone. 
Adding teacher-guided semantic distillation to the adversarial supervision yields further improvements. 
We next examine the effects of token granularity, re-noising, and supervision.

\noindent
\textbf{Effect of adaptive token granularity.} 
We first compare uniformly coarse (\emph{Base}), uniformly fine (\emph{Base$_{\text{w/ fine}}$}), and adaptive (\emph{Base$_{\text{w/ ATG}}$}) tokenization on ScreenSR. As shown in \cref{tab:ablation_atg}, uniformly fine tokenization achieves the best scores across all four reported quality metrics, but increases single-step DiT latency from $0.10$s to $0.43$s. ATG improves all four metrics over the coarse baseline while requiring $0.24$s per DiT step. ATG achieves a trade-off between quality and latency.

We next examine whether selected regions should retain their coarse tokens. The variant \emph{Base$_{\text{w/ ATG\& w/o CR}}$} replaces selected coarse tokens with fine tokens while retaining gain-guided allocation and asymmetric attention. Compared with this variant, coarse-token retention improves performance on all metrics, reducing FID by $6.75$, with the single-step DiT latency increase of $0.04$s. 
Under asymmetric attention, removing the selected coarse tokens leaves these regions without explicit representations in the coarse stream, and their fine features cannot update the coarse or text streams through attention.
The results support retaining a spatially complete coarse stream in our asymmetric architecture.

Finally, we compare \emph{Base$_{\text{w/ ATG}}$} with \emph{Base$_{\text{w/ GAG}}$}, which retains gain-guided allocation and coarse-token coverage but uses standard self-attention. Asymmetric attention improves all four quality metrics, reducing FID by $6.32$, while increasing DiT latency by $0.02$s. \Cref{fig:ablation_atg} also illustrates clearer character boundaries in the shown text example. These improvements are consistent with the intended information flow: fine tokens can access global structural and textual context without feeding their updates back into the coarse and text streams.

\begin{table}[!t]
  \centering
  \caption{Effectiveness of NGFM on ScreenSR~\cite{VOSR} with $\rho=0.35$.}
  \label{tab:ablation_ngfm}
  \vspace{-3mm}
  \resizebox{\columnwidth}{!}{%
  \begin{tabular}{@{}lcccccc@{}}
    \toprule
    & LPIPS$\downarrow$ & DISTS$\downarrow$ & FID$\downarrow$
    & NIQE$\downarrow$ & MUSIQ$\uparrow$ & MANIQA$\uparrow$ \\
    \midrule
    $\text{Base}_{\text{w/ ATG}}$
    & 0.2357 & 0.1566 & 81.86 & 4.57 & 73.65 & 0.7204 \\
    $\text{Base}_{\text{w/ ATG}+\epsilon}$
    & 0.2357 & 0.1539 & 79.29 & 4.39 & 73.82 & 0.7107 \\
    $\text{Base}_{\text{w/ ATG\&NGFM}}$
    & \textbf{0.2314} & \textbf{0.1536} & \textbf{78.46}
    & \textbf{4.37} & \textbf{73.85} & \textbf{0.7239} \\
    \bottomrule
  \end{tabular}%
  }
  \vspace{-3mm}
\end{table}

\begin{figure}[t]
    \scriptsize
    \centering
    \setlength{\tabcolsep}{1pt}
    \renewcommand{\arraystretch}{0.9}
    \begin{tabular}{cccc}
        \includegraphics[width=0.24\columnwidth]{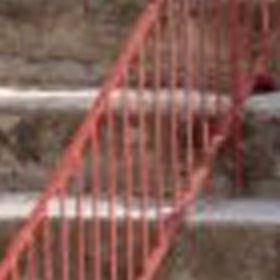} &
        \includegraphics[width=0.24\columnwidth]{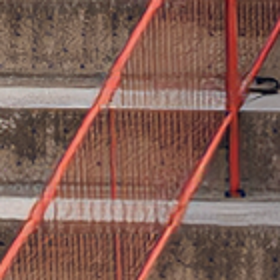} &
        \includegraphics[width=0.24\columnwidth]{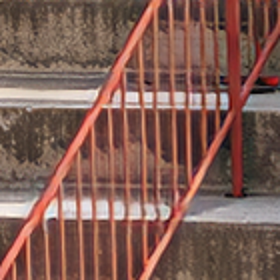} &
        \includegraphics[width=0.24\columnwidth]{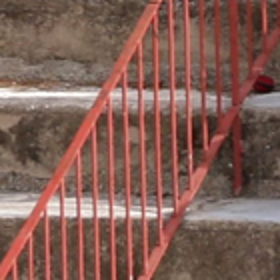} \\
        (a) $\text{LQ image}$ &
        (b) \emph{Base$_{\text{w/ ATG}+\epsilon}$} &
        (c) \emph{Base$_{\text{w/ ATG\&NGFM}}$} &
        (d) GT \\
    \end{tabular}
    \vspace{-3mm}
    \caption{
    Visual comparison of different re-noising strategies.
    Compared with \emph{Base$_{\text{w/ ATG}+\epsilon}$}, \emph{Base$_{\text{w/ ATG\&NGFM}}$} recovers fine details while better preserving observation-supported content.
    }
    \label{fig:ablation_ngfm}
    \vspace{-6mm}
\end{figure}

\noindent
\textbf{Effect of null-space guided flow matching.} 
We compare \emph{Base$_{\text{w/ ATG}}$} without re-noising, \emph{Base$_{\text{w/ ATG}+\epsilon}$} with 
unconstrained Gaussian re-noising defined by $\bm{x}_{t_2}=\bm{x}_R+\sigma_{t_2}\bm{\epsilon}$
and \emph{Base$_{\text{w/ ATG\&NGFM}}$} with null-space-guided re-noising in \cref{tab:ablation_ngfm}. 
Compared with the variant without re-noising, NGFM reduces LPIPS, DISTS, and FID by $0.0043$, $0.0030$, and $3.40$, respectively, while improving all three reported no-reference quality scores.
Unconstrained re-noising improves four of the six reported metrics over the no-re-noising variant but yields a lower MANIQA score.
The results favor our configuration on LPIPS, DISTS, FID, and all reported no-reference quality measures.

We further show our visual comparison with unconstrained re-noising in \cref{fig:ablation_ngfm}.
Unconstrained re-noising perturbations can alter image content and structures supported by the LQ observation.
In contrast, NGFM approximately constrains these perturbations to the local null space of the smoothing model's Jacobian, thereby better preserving LQ observation consistency during detail refinement.

\begin{figure}[t]
    \scriptsize
    \centering
    \setlength{\tabcolsep}{1pt}
    \renewcommand{\arraystretch}{0.9}
    \begin{tabular}{cccc}
        \includegraphics[width=0.24\columnwidth]{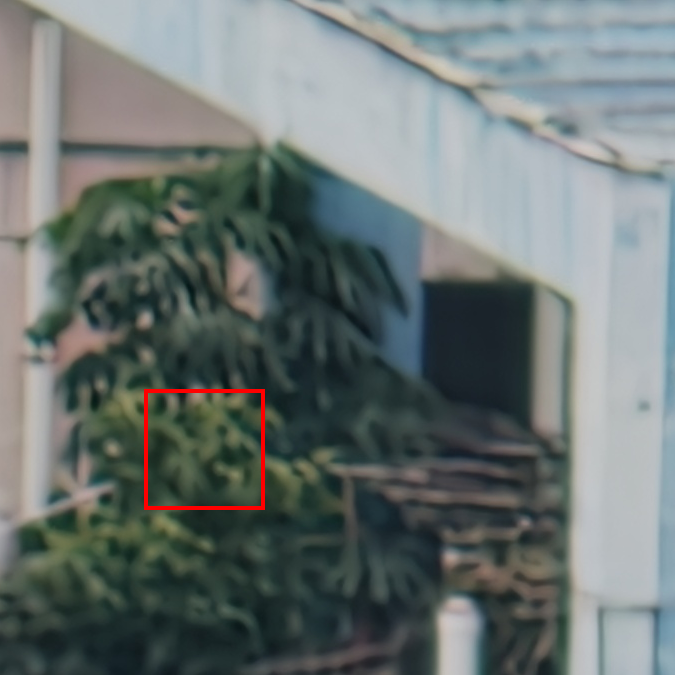} &
        \includegraphics[width=0.24\columnwidth]{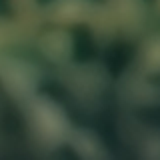} &
        \includegraphics[width=0.24\columnwidth]{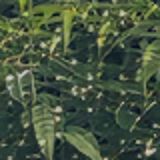} &
        \includegraphics[width=0.24\columnwidth]{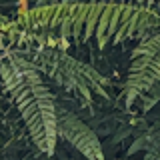} \\
        (a) $\text{LQ image}$ &
        (b) $\text{LQ patch}$ &
        (c) \emph{Base$_{\text{w/ ATG\&NGFM}}$} &
        (d) Ours \\
    \end{tabular}
    \vspace{-3mm}
    \caption{
    Visual comparison with \emph{Base$_{\text{w/ ATG\&NGFM}}$}.
    %
    Our method recovers more coherent leaf structures and natural foliage textures.
    }
    \label{fig:ablation_dmsd}
    \vspace{-6mm}
\end{figure}

\noindent 
\textbf{Effect of teacher-guided semantic distillation.}
To evaluate the contribution of teacher-guided semantic distillation within DMSD, we compare our full model with \emph{Base$_{\text{w/ ATG\&NGFM}}$}, which retains adversarial distribution supervision but omits semantic distillation. The results in \cref{tab:ablation_total} support the usefulness of the teacher-derived refinement signal alongside adversarial supervision in the tested configuration.
\Cref{fig:ablation_dmsd} presents a qualitative example from MobileSR-278. The variant without semantic distillation produces sharp local textures with fragmented foliage patterns, while the full model exhibits more coherent leaf-like structures. 
%
%
These results suggest that teacher-derived semantic guidance complements adversarial supervision in producing more semantically plausible details.
\section{Conclusion}
We presented NAGDiff, a two-step pixel-space diffusion framework for image super-resolution that separates structural anchor reconstruction from selective detail refinement. 
NGFM approximately projects re-noising perturbations onto the local Jacobian null space of a learned smoothing operator to limit their first-order effect on the smoothed anchor. 
ATG allocates additional fine tokens according to predicted reconstruction gains while retaining a spatially complete coarse stream, with asymmetric attention controlling cross-stream interaction.
DMSD assigns distribution alignment to adversarial supervision from real HQ images and semantic refinement to a frozen diffusion teacher. 
Together, these designs coordinate perturbation direction, representation capacity, and training supervision for selective generative refinement. 
Experiments demonstrate consistent improvements in no-reference perceptual quality over the compared diffusion-based methods, while ablations characterize the contributions of individual components and the quality–efficiency trade-off of adaptive tokenization.


\section{LLM Usage Statement}
We used OpenAI’s ChatGPT for language editing and figure layout. We use LLaVA~\cite{LLaVA} to generate textual descriptions for the training images. The authors reviewed and verified all content and take full responsibility for the submitted work.

{
    \small
    \bibliographystyle{ieeenat_fullname}
    \bibliography{main}
}

\clearpage
\onecolumn
\setcounter{page}{1}
\maketitlesupplementary

\section*{\centering Overview}

In this supplementary material, we first describe how the reconstruction-gain predictor is trained to estimate the regional benefit of fine tokenization for ATG (\cref{sec:supp_gain_predictor}).
We then detail the implementation of null-space guidance and evaluate how the conjugate-gradient iteration budget affects local observation sensitivity and projection time (\cref{sec:supp_ngfm}).
For DMSD, we derive the connection between the semantic refinement objective and classifier score distillation, and give the complete generator training objective (\cref{sec:supp_dmsd}).
%
%
Our ablation studies compare reconstruction gain with alternative mask sources for ATG (\cref{sec:supp_atg_mask_source}).
We further examine the effects of NGFM on structural consistency and detail refinement, together with the influence of the re-noising scale (\cref{sec:supp_ngfm_ablation}).
For DMSD, we evaluate the effects of the supervision objective and distillation noise range (\cref{sec:supp_dmsd_ablation}).
%
Finally, we benchmark inference time (\cref{sec:complexity}), present additional qualitative comparisons on the ScreenSR~\cite{VOSR} and MobileSR-278 benchmarks (\cref{sec:visual}), and briefly discuss the limitations of our method (\cref{sec:supp_limitations}).

\renewcommand{\thesection}{\Alph{section}}
\setcounter{section}{0}
\section{Learning a Reconstruction-Gain Predictor}
\label{sec:supp_gain_predictor}
As described in the main paper, we employ a lightweight CNN $P_{\eta}$ to predict a reconstruction-gain map $\bm{x}_G=P_{\eta}(\bm{x}_L)$ from the LQ input $\bm{x}_L$.
Each score $s_i=\bm{x}_G(i)$ estimates the benefit of fine over coarse tokenization for a non-overlapping $16\times16$ region $\Omega_i$.
The predictor is trained using gain regression and ranking supervision derived from two frozen restoration models.

\noindent\textbf{Predictor architecture.}
The lightweight CNN $P_{\eta}$ consists of a $3\times3$ convolution mapping the RGB input to 32 feature channels, followed by four residual blocks.
Each block contains two $3\times3$ convolutions with a SiLU~\cite{SiLU} activation between them.
A $16\times16$ average-pooling layer with stride 16 aggregates the features within each region, and a final $1\times1$ convolution produces one scalar score per region.
The output scores are unconstrained to accommodate both positive and negative gains.

\noindent\textbf{Supervision construction.}
To construct the supervision targets, we use two separately fine-tuned L2P-based~\cite{L2P} restoration models with different tokenization granularities.
The coarse model uniformly uses $16\times16$ patches over the entire image, whereas the fine model uniformly uses $8\times8$ patches.
Both models are fine-tuned using the same training data and hyperparameter settings described in Sec.~4.1 and remain frozen during predictor training.
Given the same LQ input $\bm{x}_L$, the two models produce reconstructions $\widehat{\bm{x}}_H^{\mathrm{C}}$ and $\widehat{\bm{x}}_H^{\mathrm{F}}$, respectively.
We partition both reconstructions and the paired HQ image $\bm{x}_H$ into $N$ corresponding non-overlapping $16\times16$ regions $\{\Omega_i\}_{i=1}^{N}$ and define the reconstruction gain for each region as
\begin{equation}
    d_i =
    \frac{1}{3|\Omega_i|}
    \sum_{\bm{p}\in\Omega_i}
    \left(
    \left\|
    \widehat{\bm{x}}_H^{\mathrm{C}}(\bm{p})
    -\bm{x}_H(\bm{p})
    \right\|_2^2
    -
    \left\|
    \widehat{\bm{x}}_H^{\mathrm{F}}(\bm{p})
    -\bm{x}_H(\bm{p})
    \right\|_2^2
    \right),
    \label{eq:reconstruction_gain}
\end{equation}
where $\bm{x}_H$ is the paired HQ image, $\bm{p}$ denotes a spatial pixel location, and $\bm{x}_H(\bm{p})\in\mathbb{R}^{3}$ is its RGB vector.
Here, $|\Omega_i|=16^2$ is the number of spatial pixels in region $\Omega_i$, and all image values are represented in $[-1,1]$.
A positive $d_i$ indicates that the fine-tokenization model achieves a lower regional mean squared error than the coarse-tokenization model.
We retain the sign of each gain and normalize the targets independently for each image:
\begin{equation}
    z_i =
    \frac{d_i}{
    \max\left(
    \frac{1}{N}\sum_{j=1}^{N}|d_j|,
    \delta
    \right)},
    \qquad \delta=10^{-6}.
    \label{eq:gain_normalization}
\end{equation}
The predicted scores $s_i$ are trained to approximate these normalized gains.

\noindent\textbf{Training objective.}
We optimize the predictor using an MSE regression loss and a pairwise ranking loss:
\begin{equation}
    \mathcal{L}_{\mathrm{gain}}
    =
    \frac{1}{N}\sum_{i=1}^{N}(s_i-z_i)^2
    +
    \frac{\beta}{|\mathcal{P}|}
    \sum_{(i,j)\in\mathcal{P}}
    \log\left(1+\exp\left(-(s_i-s_j)\right)\right),
    \label{eq:gain_prediction}
\end{equation}
where $\beta=0.2$ and $\mathcal{P}$ denotes the collection of retained region pairs, with both regions in each pair belonging to the same image.
Specifically, we sort regions by their target gains $z_i$ and consider the top-$25\%$ and top-$50\%$ selection boundaries.
For each boundary, we sample 256 candidate pairs, with one region drawn from the approximately $10\%$ of regions immediately above the boundary and the other from the approximately $10\%$ immediately below it.
Only pairs satisfying $z_i>z_j+0.05$ are retained.
%
If the whole batch contains no valid pair, the ranking term is exactly zero, so that step reduces to the regression objective alone.
This term encourages the predictor to preserve the ordering of regions near the selection boundaries.
%
%
We train $P_{\eta}$ for 6,000 iterations using the same training data and optimizer settings described in Sec.~4.1, while keeping both restoration models frozen.

\section{Implementation and Validation of Observation-Preserving Null-Space Guidance}
\label{sec:supp_ngfm}

\noindent\textbf{Observation-preserving operator.}
The observation-preserving operator $D_\phi$ is a fully convolutional network.
Specifically, a $3\times3$ convolution maps the RGB input to 32 channels, followed by four residual blocks at the same width.
Each block contains two $3\times3$ convolutions with a SiLU~\cite{SiLU} activation between them.
A final $3\times3$ convolution maps the features back to RGB at the input resolution.
We optimize $D_\phi$ for $6{,}000$ iterations with the objective in Eq.~(3) , using the training data and optimizer settings described in Sec.~4.1.
We then freeze $D_\phi$ for Jacobian computation and null-space-guided refinement.

\noindent\textbf{Approximate null-space projection.}
The normal equation $J_R^\top J_R\bm{q}=J_R^\top J_R\bm{\epsilon}$ in Sec.~3.2 of the main paper is the first-order optimality condition for minimizing $\|J_R(\bm{\epsilon}-\bm{q})\|_2^2$ with respect to $\bm{q}$.
Starting from zero, the conjugate-gradient (CG) iterates remain in $\operatorname{range}(J_R^\top)$, the orthogonal complement of $\ker(J_R)$ in $\mathbb{R}^{n}$.
The unique solution within this complement is $J_R^\dagger J_R\bm{\epsilon}$.
Subtracting it from $\bm{\epsilon}$ yields the exact null-space projection $P_R\bm{\epsilon}$ in 
Eq.~(5).

We use a maximum of two CG iterations by default and vary this budget in \cref{tab:supp_ngfm_local_insensitivity}.
We hold the linearization point $\bm{x}_R$ in Eq.~(4)
fixed and apply $J_R^\top J_R$ through a forward-mode Jacobian--vector product followed by a reverse-mode vector--Jacobian product.
Both products use the output of $D_\phi$ before clipping to avoid zero derivatives introduced by clipping.
In exact arithmetic, each CG iterate minimizes the squared response over its current search subspace, which contains the zero solution candidate $\bm{q}=\bm{0}$.
Thus, the residual in 
Eq.~(5) satisfies
$\|J_R\widetilde{\bm{\epsilon}}_{\mathcal N}\|_2
\leq \|J_R\bm{\epsilon}\|_2$.
The smoothing objective in 
Eq.~(3) leaves the rank of $J_R$ unconstrained, so we evaluate the sensitivity of the residual used for re-noising in 
Eq.~(6) directly.

\begin{table}[H]
\centering
\caption{Local sensitivity of $D_\phi$ and NGFM projection latency by CG iteration count. Ratios are relative to paired Gaussian perturbations. Overall gives the equal-weight mean over all 661 test images.}
\label{tab:supp_ngfm_local_insensitivity}
\vspace{-3mm}
\small
\renewcommand{\arraystretch}{1.05}
\begin{tabular}{@{}ll*{6}{c}@{}}
\toprule
$m$ & Metrics & RealSR & DRealSR & ScreenSR & RealPhoto60 & MobileSR-278 & \textbf{Overall} \\
\midrule
\multirow{3}{*}{1}
& $r_{\mathrm{J}}$   & 0.859 & 0.859 & 0.858 & 0.859 & 0.861 & 0.860 \\
& $r_{\mathrm{out}}$ & 0.645 & 0.645 & 0.644 & 0.647 & 0.649 & 0.647 \\
& Latency (ms)       & 26.30 & 26.30 & 26.35 & 97.28 & 135.13 & 78.53 \\
\addlinespace
\multirow{3}{*}{\textbf{2}}
& $r_{\mathrm{J}}$   & 0.656 & 0.656 & 0.655 & 0.656 & 0.657 & 0.656 \\
& $r_{\mathrm{out}}$ & 0.375 & 0.375 & 0.374 & 0.375 & 0.376 & 0.375 \\
& Latency (ms)       & 39.83 & 43.73 & 39.90 & 144.70 & 203.48 & 118.74 \\
\addlinespace
\multirow{3}{*}{4}
& $r_{\mathrm{J}}$   & 0.462 & 0.462 & 0.462 & 0.461 & 0.463 & 0.462 \\
& $r_{\mathrm{out}}$ & 0.197 & 0.197 & 0.197 & 0.196 & 0.197 & 0.197 \\
& Latency (ms)       & 65.63 & 65.65 & 65.81 & 240.88 & 337.62 & 195.97 \\
\addlinespace
\multirow{3}{*}{8}
& $r_{\mathrm{J}}$   & 0.295 & 0.295 & 0.295 & 0.295 & 0.296 & 0.296 \\
& $r_{\mathrm{out}}$ & 0.086 & 0.086 & 0.086 & 0.086 & 0.086 & 0.086 \\
& Latency (ms)       & 118.12 & 118.22 & 118.31 & 432.41 & 608.32 & 352.86 \\
\bottomrule
\end{tabular}
\vspace{-3mm}
\end{table}

\noindent\textbf{Empirical validation of local insensitivity.}
For each test image, we obtain the anchor $\bm{x}_R$ from the first flow update of the full NAGDiff model and compare a Gaussian draw $\bm{\epsilon}$ with its projected counterpart $\widetilde{\bm{\epsilon}}_{\mathcal N}$ from 
Eq.~(5).
To account for differences in perturbation magnitude, we compare the first-order responses per unit perturbation norm:
\begin{equation}
r_{\mathrm{J}}
=
\frac{
\|J_R\widetilde{\bm{\epsilon}}_{\mathcal N}\|_2 /
\|\widetilde{\bm{\epsilon}}_{\mathcal N}\|_2
}{
\|J_R\bm{\epsilon}\|_2 /
\|\bm{\epsilon}\|_2
}.
\label{eq:supp_ngfm_jacobian_ratio}
\end{equation}
A value of $r_{\mathrm{J}}<1$ indicates that the projected direction elicits a weaker first-order response at equal perturbation norm under the local linearization in 
Eq.~(4).
We also compare the changes in the smoothed anchor at the re-noising scale used in 
Eq.~(6).
Let $\Delta_\phi(\bm{\delta})=D_\phi(\bm{x}_R+\bm{\delta})-D_\phi(\bm{x}_R)$ denote the change in the unclipped output induced by a displacement $\bm{\delta}$.
Using the same $\sigma_{t_2}$ and Gaussian draw for both perturbations, we compute
\begin{equation}
r_{\mathrm{out}}
=
\frac{
\|\Delta_\phi(\sigma_{t_2}\widetilde{\bm{\epsilon}}_{\mathcal N})\|_2
}{
\|\Delta_\phi(\sigma_{t_2}\bm{\epsilon})\|_2
}.
\label{eq:supp_ngfm_output_ratio}
\end{equation}
A value of $r_{\mathrm{out}}<1$ indicates that the projected perturbation changes the smoothed anchor less than the paired Gaussian perturbation at the inference re-noising scale, reflecting the combined effects of perturbation direction and magnitude.
\Cref{tab:supp_ngfm_local_insensitivity} shows that increasing the number of CG iterations m consistently lowers both mean response ratios across the five datasets while increasing projection latency.
Across all 661 test images, increasing the count from one to two iterations lowers the mean $r_{\mathrm{J}}$ from $0.860$ to $0.656$ and the mean $r_{\mathrm{out}}$ from $0.647$ to $0.375$, at an additional projection cost of $40.21$ ms per image.
Increasing the count from two to four iterations yields a comparable absolute reduction in $r_{\mathrm{J}}$ and a smaller reduction in $r_{\mathrm{out}}$, while adding nearly twice as much projection time ($77.23$ ms per image).
As shown in \cref{tab:supp_ngfm_marginal_gain}, the reductions per additional 100 ms fall from $0.506$ to $0.251$ for $r_{\mathrm{J}}$ and from $0.675$ to $0.231$ for $r_{\mathrm{out}}$ when comparing the increase from one to two iterations with the increase from two to four, and decline further from four to eight iterations.
We therefore use \textbf{two CG iterations by default} to balance response reduction and projection cost.
%
%

%
\begin{table}[H]
\centering
\caption{Latency-normalized gains across CG iteration counts. Each gain is the decrease in the Overall mean response ratio per additional 100 ms of NGFM projection time.}
\label{tab:supp_ngfm_marginal_gain}
\vspace{-3mm}
\small
\renewcommand{\arraystretch}{1.05}
\begin{tabular}{@{}cccc@{}}
\toprule
\multirow{2}{*}{CG iterations}
& \multirow{2}{*}{Added latency (ms)}
& \multicolumn{2}{c}{Latency-normalized gain} \\
\cmidrule(lr){3-4}
& & $r_{\mathrm{J}}$ & $r_{\mathrm{out}}$ \\
\midrule
$1\to2$ &  40.21 & 0.507 & 0.676 \\
$2\to4$ &  77.23 & 0.251 & 0.231 \\
$4\to8$ & 156.89 & 0.106 & 0.071 \\
\bottomrule
\end{tabular}
\vspace{-3mm}
\end{table}

\section{DMSD Derivation and Complete Training Objective}
\label{sec:supp_dmsd}

\noindent\textbf{Equivalence to classifier score distillation.}
As described in 
Sec.~3.3, DMSD uses real HQ images for distribution matching and a frozen teacher to guide the reconstruction of ambiguous details.
To identify the signal used by $\mathcal{L}_{\mathrm{sem}}$ in 
Eq.~(7), we first isolate the contribution of semantic conditioning to the variational score distillation (VSD) gradient.
Let $J_\theta=\partial\widehat{\bm{x}}_H/\partial\theta$ be the Jacobian of the final reconstruction with respect to the parameters of $G_\theta$, and let $\widetilde{\bm{x}}_t=(1-\sigma_t)\widehat{\bm{x}}_H+\sigma_t\bm{\epsilon}$ denote the perturbed reconstruction at timestep $t$, where $\bm{\epsilon}\sim\mathcal{N}(0,I)$.
For brevity, we omit the arguments of the velocity predictions, which are evaluated at the same $\widetilde{\bm{x}}_t$ and timestep $t$ under their respective text conditions.
In the velocity parameterization, the VSD gradient with classifier-free guidance (CFG) takes the form~\cite{OSEDiff,CSD}
\begin{equation}
    \nabla_\theta\mathcal{L}_{\mathrm{VSD}}
    =
    \mathbb{E}\!\left[
        w(t)J_\theta^\top
        \bigl(v_\omega^{\mathrm{cfg}}-v_{\omega'}^{\mathrm{cond}}\bigr)
    \right],
    \label{eq:supp_dmso_vsd}
\end{equation}
where $\omega$ and $\omega'$ parameterize the frozen teacher and the auxiliary diffusion model fine-tuned on generator outputs, respectively.
The per-sample weight $w(t)$ incorporates timestep scaling and normalization by the residual between the reconstruction and the CFG denoised prediction of the teacher model.
Substituting $v_\omega^{\mathrm{cfg}}=v_\omega^{\mathrm{uncond}}+\lambda_{\mathrm{cfg}}(v_\omega^{\mathrm{cond}}-v_\omega^{\mathrm{uncond}})$ into \cref{eq:supp_dmso_vsd} gives~\cite{DecoupledDMD}
\begin{equation}
    v_\omega^{\mathrm{cfg}}-v_{\omega'}^{\mathrm{cond}}
    =
    \underbrace{v_\omega^{\mathrm{cond}}-v_{\omega'}^{\mathrm{cond}}}_{\text{distribution matching}}
    +
    \underbrace{(\lambda_{\mathrm{cfg}}-1)\bigl(v_\omega^{\mathrm{cond}}-v_\omega^{\mathrm{uncond}}\bigr)}_{\text{semantic distillation}},
    \label{eq:supp_dmso_vsd_decomp}
\end{equation}
where $\lambda_{\mathrm{cfg}}$ is the guidance scale.
The second term isolates the response of the frozen teacher to semantic conditioning.
PiSA-SR formulates classifier score distillation (CSD) by comparing the unconditional and CFG denoised predictions of the teacher model at the same noisy latent~\cite{PiSA-SR}.
Adapting this update to our pixel-space velocity parameterization with the same weighting rule as in \cref{eq:supp_dmso_vsd} gives
\begin{equation}
\begin{aligned}
    \nabla_\theta\mathcal{L}_{\mathrm{CSD}}
    &=
    \mathbb{E}\!\left[
        w(t)J_\theta^\top
        \bigl(v_\omega^{\mathrm{cfg}}-v_\omega^{\mathrm{uncond}}\bigr)
    \right] \\
    &=
    \mathbb{E}\!\left[
        w(t)J_\theta^\top
        \lambda_{\mathrm{cfg}}
        \bigl(v_\omega^{\mathrm{cond}}-v_\omega^{\mathrm{uncond}}\bigr)
    \right].
\end{aligned}
\label{eq:supp_dmso_csd}
\end{equation}
The CSD update uses $v_\omega^{\mathrm{cfg}}-v_\omega^{\mathrm{uncond}}$, and the VSD semantic component in \cref{eq:supp_dmso_vsd_decomp} is $v_\omega^{\mathrm{cfg}}-v_\omega^{\mathrm{cond}}$.
Expanding these differences yields the same conditional--unconditional velocity difference with coefficients $\lambda_{\mathrm{cfg}}$ and $\lambda_{\mathrm{cfg}}-1$, respectively.
For the same reconstruction, noise draw, and text conditions and a shared guidance scale $\lambda_{\mathrm{cfg}}>1$, the per-sample CSD update is therefore $\lambda_{\mathrm{cfg}}/(\lambda_{\mathrm{cfg}}-1)$ times the VSD semantic update.
The generator gradient of $\mathcal{L}_{\mathrm{sem}}$ in 
Eq.~(7) is thus given by the pixel-space CSD gradient in \cref{eq:supp_dmso_csd}, with the expectation restricted to noise levels $\sigma_t\leq\sigma_{t_2}$, where $\sigma_{t_2}$ is the re-noising scale in 
Eq.~(6).

\noindent\textbf{Complete training objective.}
We supervise both the structural anchor $\bm{x}_R$ and the final reconstruction $\widehat{\bm{x}}_H$ with the paired HQ target $\bm{x}_H$.
For a prediction $\bm{y}$, the reconstruction loss combines pixelwise mean squared error (MSE) and the Dv3D perceptual loss from OMGSR~\cite{OMGSR}:
\begin{equation}
    \mathcal{L}_{\mathrm{rec}}(\bm{y},\bm{x}_H)
    =
    \mathcal{L}_{\mathrm{MSE}}(\bm{y},\bm{x}_H)
    +
    5\,\mathcal{L}_{\mathrm{Dv3D}}(\bm{y},\bm{x}_H).
    \label{eq:supp_dmso_reconstruction}
\end{equation}
%
We jointly optimize anchor reconstruction and detail refinement with
\begin{equation}
    \mathcal{L}_G = \mathcal{L}_{\mathrm{rec}}(\bm{x}_R,\bm{x}_H) + 0.1\,\mathcal{L}_{\mathrm{dist}}(\bm{x}_R) + \mathcal{L}_{\mathrm{rec}}(\widehat{\bm{x}}_H,\bm{x}_H) + \mathcal{L}_{\mathrm{DMSD}},
    \label{eq:supp_dmso_complete_objective}
\end{equation}
where $\mathcal{L}_{\mathrm{dist}}$ is the adversarial generator loss from OMGSR~\cite{OMGSR}.
We apply 
Eq.~(7) to $\widehat{\bm{x}}_H$ with $\lambda_{\mathrm{dist}}=0.5$ and $\lambda_{\mathrm{sem}}=1$.
For $\mathcal{L}_{\mathrm{sem}}$, we use \cref{eq:supp_dmso_csd} with $\lambda_{\mathrm{cfg}}=2$ and $\sigma_t\leq\sigma_{t_2}$.
The generator and unconditional branch of the frozen teacher use empty prompts, and the conditional branch uses the paired HQ caption.

\section{Ablation on ATG Mask Sources}
\label{sec:supp_atg_mask_source}

To assess the effectiveness of predicted reconstruction gain for fine-token allocation, we compare the criterion used in \emph{Base$_{\text{w/ ATG}}$} with random selection, the detail map used in FiDeSR (FiDeSR Detail Map)~\cite{FiDeSR}, and two saliency-based alternatives: fine-grained center--surround saliency (Sal-FG)~\cite{saliency1} and spectral residual saliency (Sal-SR)~\cite{saliency2}, using \emph{Base} as the baseline.
All adaptive variants use a selection ratio of $\rho=0.35$ at inference, with the remaining configuration held fixed.

\noindent\textbf{Quantitative comparison.}
As shown in \cref{tab:supp_atg_mask_source}, \emph{Base$_{\text{w/ ATG}}$} improves over \emph{Base} on six of the seven metrics, with a small degradation in NIQE (4.57 vs.\ 4.53).
It outperforms Random on all seven metrics and FiDeSR Detail Map on six, while FiDeSR Detail Map achieves the lowest FID (80.45).
Among all variants, \emph{Base$_{\text{w/ ATG}}$} obtains the best LPIPS, MUSIQ, MANIQA, and CLIPIQA+ scores; Sal-FG achieves a marginally lower DISTS (0.1565 vs.\ 0.1566), while Sal-SR achieves the lowest NIQE (4.43).
Overall, predicted reconstruction gain provides consistently strong performance across the metrics, while the alternative mask sources retain advantages on individual metrics.

\noindent\textbf{Qualitative comparison.}
\Cref{fig:supp_atg_mask_source} compares reconstructed text patches obtained with different mask sources.
\emph{Base} and Random produce irregular character contours and distorted strokes, particularly in the upper text line.
FiDeSR Detail Map improves the legibility of the lower line but retains malformed characters near the right end of the upper line, while Sal-FG exhibits doubled edges and Sal-SR leaves several character shapes poorly resolved.
In contrast, \emph{Base$_{\text{w/ ATG}}$} reconstructs better-defined character boundaries and more closely matches the HQ letter shapes, particularly in ``LIFE-CHANGING.''
At the same fine-token allocation ratio, this example illustrates the benefit of selecting regions according to predicted reconstruction gain rather than image detail or visual saliency alone.

\begin{table}[H]
\centering
\caption{Quantitative comparison of different mask sources on ScreenSR~\cite{VOSR}. All adaptive variants use a selection ratio of $\rho=0.35$.}
\label{tab:supp_atg_mask_source}
\vspace{-3mm}
\small
\setlength{\tabcolsep}{6pt}
\begin{tabular}{lccccccc}
\toprule
Method
& LPIPS$\downarrow$
& DISTS$\downarrow$
& FID$\downarrow$
& NIQE$\downarrow$
& MUSIQ$\uparrow$
& MANIQA$\uparrow$
& CLIPIQA+$\uparrow$ \\
\midrule
\emph{Base}
& 0.2490 & 0.1684 & 86.70 & 4.53 & 73.39 & 0.7028 & 0.6151 \\
Random
& 0.2440 & 0.1761 & 87.72 & 6.02 & 73.28 & 0.6938 & 0.6286 \\
FiDeSR Detail Map
& 0.2745 & 0.1634 & \textbf{80.45} & 4.68 & 71.61 & 0.6991 & 0.6394 \\
Sal-FG
& 0.2412 & \textbf{0.1565} & 81.67 & 4.51 & 73.52 & 0.7012 & 0.6554 \\
Sal-SR
& 0.2431 & 0.1623 & 84.38 & \textbf{4.43} & 73.40 & 0.7197 & 0.6488 \\
\emph{Base$_{\text{w/ ATG}}$}
& \textbf{0.2357} & 0.1566 & 81.86 & 4.57 & \textbf{73.65} & \textbf{0.7204} & \textbf{0.6786} \\
\bottomrule
\end{tabular}
\vspace{-3mm}
\end{table}

\begin{figure*}[!t]
  \centering
  \begingroup
  \setlength{\tabcolsep}{2pt}
  \captionsetup[subfigure]{
    font=small,
    skip=2pt,
    belowskip=0pt,
    justification=centering,
    singlelinecheck=false
  }

  \begin{tabular}{@{}cccc@{}}

    \begin{subfigure}[t]{\dimexpr(\textwidth-6\tabcolsep)/4\relax}
      \vspace{0pt}
      \centering
      \includegraphics[width=\linewidth]{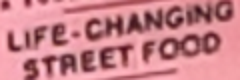}
      \caption*{LQ patch}

      \vspace{1.5pt}
      \includegraphics[width=\linewidth]{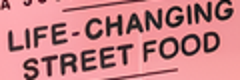}
      \caption*{HQ patch}
    \end{subfigure}
    &
    \begin{subfigure}[t]{\dimexpr(\textwidth-6\tabcolsep)/4\relax}
      \vspace{0pt}
      \centering
      \includegraphics[width=\linewidth]{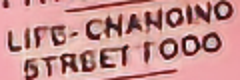}
      \caption*{$\text{Base}$}

      \vspace{1.5pt}
      \includegraphics[width=\linewidth]{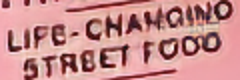}
      \caption*{Sal-FG}
    \end{subfigure}
    &
    \begin{subfigure}[t]{\dimexpr(\textwidth-6\tabcolsep)/4\relax}
      \vspace{0pt}
      \centering
      \includegraphics[width=\linewidth]{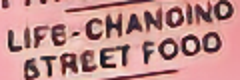}
      \caption*{Random}

      \vspace{1.5pt}
      \includegraphics[width=\linewidth]{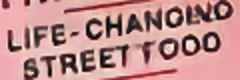}
      \caption*{Sal-SR}
    \end{subfigure}
    &
    \begin{subfigure}[t]{\dimexpr(\textwidth-6\tabcolsep)/4\relax}
      \vspace{0pt}
      \centering
      \includegraphics[width=\linewidth]{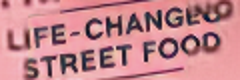}
      \caption*{FiDeSR Detail Map}

      \vspace{1.5pt}
      \includegraphics[width=\linewidth]{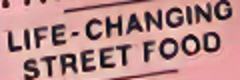}
      \caption*{$\text{Base}_{\text{w/ ATG}}$}
    \end{subfigure}

  \end{tabular}
  \endgroup

  \vspace{-3mm}
  \caption{Qualitative comparison of mask sources for fine-token allocation on the ScreenSR~\cite{VOSR} benchmark. All adaptive variants use the same selection ratio of $\rho=0.35$.}
  \label{fig:supp_atg_mask_source}
  \vspace{-3mm}
\end{figure*}

\section{Ablation of NGFM}
\label{sec:supp_ngfm_ablation}
We further evaluate the role of NGFM in recovering fine details while preserving observation-supported structures.
We compare \emph{Base$_{\text{w/ ATG}}$}, \emph{Base$_{\text{w/ ATG}+\epsilon}$}, and \emph{Base$_{\text{w/ ATG\&NGFM}}$} on the MobileSR-278 benchmark, examining structural consistency and detail refinement.
We then vary the second-step re-noising scale $\sigma_{t_2}$ to investigate its influence on detail refinement.

\begin{figure*}[!t]
  \centering
  \captionsetup[subfigure]{font=small, skip=2pt,
    justification=centering, singlelinecheck=false}
  \begin{subfigure}[t]{0.4825\textwidth}
    \vspace{0pt}\centering
    \includegraphics[width=\linewidth]{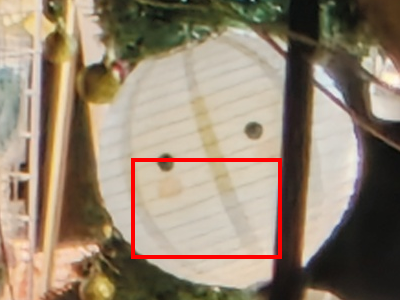}
    \caption*{LQ image from MobileSR-278}
  \end{subfigure}\hfill%
  \begin{minipage}[t]{0.5075\textwidth}
    \vspace{0pt}\centering
    \begin{subfigure}[t]{0.49\linewidth}
      \vspace{0pt}\centering
      \includegraphics[width=\linewidth]{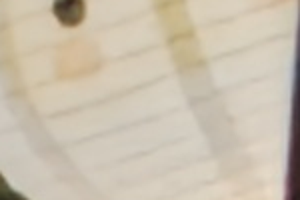}
      \caption*{(a1) LQ patch}
    \end{subfigure}\hfill%
    \begin{subfigure}[t]{0.49\linewidth}
      \vspace{0pt}\centering
      \includegraphics[width=\linewidth]{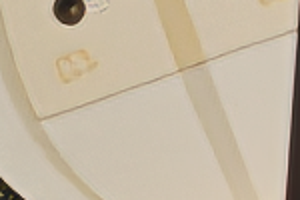}
      \caption*{(b1) $\text{Base}_{\text{w/ ATG}}$}
    \end{subfigure}
    \par\vspace{1pt}
    \begin{subfigure}[t]{0.49\linewidth}
      \vspace{0pt}\centering
      \includegraphics[width=\linewidth]{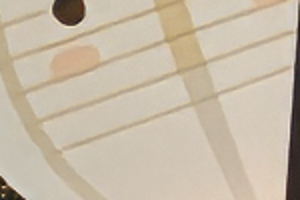}
      \caption*{(c1) $\text{Base}_{\text{w/ ATG}+\epsilon}$}
    \end{subfigure}\hfill%
    \begin{subfigure}[t]{0.49\linewidth}
      \vspace{0pt}\centering
      \includegraphics[width=\linewidth]{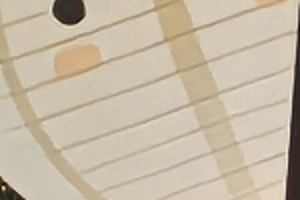}
      \caption*{(d1) $\text{Base}_{\text{w/ ATG\&NGFM}}$}
    \end{subfigure}
  \end{minipage}\par

  \vspace{1pt}

  \begin{subfigure}[t]{0.4825\textwidth}
    \vspace{0pt}\centering
    \includegraphics[width=\linewidth]{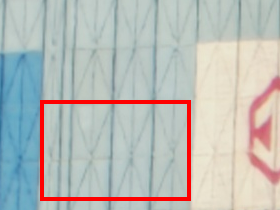}
    \caption*{LQ image from MobileSR-278}
  \end{subfigure}\hfill%
  \begin{minipage}[t]{0.5075\textwidth}
    \vspace{0pt}\centering
    \begin{subfigure}[t]{0.49\linewidth}
      \vspace{0pt}\centering
      \includegraphics[width=\linewidth]{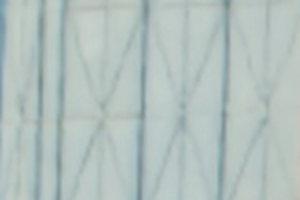}
      \caption*{(a2) LQ patch}
    \end{subfigure}\hfill%
    \begin{subfigure}[t]{0.49\linewidth}
      \vspace{0pt}\centering
      \includegraphics[width=\linewidth]{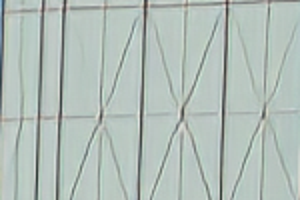}
      \caption*{(b2) $\text{Base}_{\text{w/ ATG}}$}
    \end{subfigure}
    \par\vspace{1pt}
    \begin{subfigure}[t]{0.49\linewidth}
      \vspace{0pt}\centering
      \includegraphics[width=\linewidth]{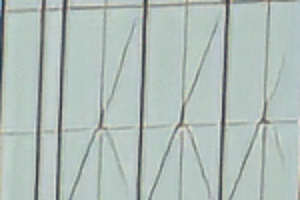}
      \caption*{(c2) $\text{Base}_{\text{w/ ATG}+\epsilon}$}
    \end{subfigure}\hfill%
    \begin{subfigure}[t]{0.49\linewidth}
      \vspace{0pt}\centering
      \includegraphics[width=\linewidth]{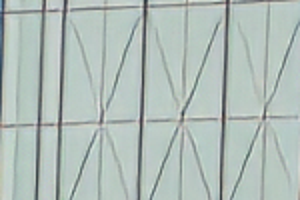}
      \caption*{(d2) $\text{Base}_{\text{w/ ATG\&NGFM}}$}
    \end{subfigure}
  \end{minipage}\par
  
  \vspace{-3mm}
  \caption{Qualitative comparison of \emph{Base$_{\text{w/ ATG}}$}, \emph{Base$_{\text{w/ ATG}+\epsilon}$}, and \emph{Base$_{\text{w/ ATG\&NGFM}}$} on the MobileSR-278 benchmark. \emph{Base$_{\text{w/ ATG\&NGFM}}$} recovers fine lines while better preserving the spacing, orientation, and geometric arrangements discernible in the input observations.}
\label{fig:supp_ngfm_structure}
  \vspace{-3mm}
\end{figure*}

\noindent\textbf{Effect of NGFM on structural consistency.}
\Cref{fig:supp_ngfm_structure} compares the three variants on regions containing thin lines and repeated geometric structures.
In the first example, \emph{Base$_{\text{w/ ATG}}$} largely removes the fine lines visible in the LQ patch, producing an overly smooth surface in (b1).
Gaussian re-noising recovers repeated lines in (c1), but changes their spacing and arrangement relative to the input.
NGFM reconstructs a more complete set of lines in (d1), with spacing and orientation that more closely follow the observable structure.
In the second example, the variants in (b2) and (c2) alter the diagonal segments and their intersections, whereas (d2) better preserves the geometric arrangement discernible in the LQ patch.
These examples illustrate that NGFM supports detail recovery while reducing unintended changes to the underlying structure.

\begin{figure*}[!t]
  \centering
  \captionsetup[subfigure]{font=small, skip=2pt,
    justification=centering, singlelinecheck=false}

  \begin{subfigure}[t]{0.4825\textwidth}
    \vspace{0pt}\centering
    \includegraphics[width=\linewidth]{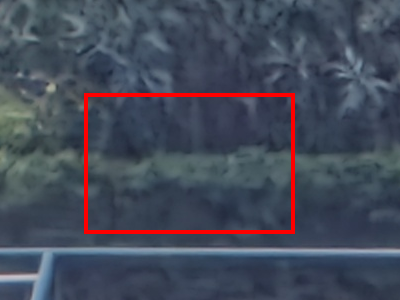}
    \caption*{LQ image from MobileSR-278}
  \end{subfigure}\hfill%
  \begin{minipage}[t]{0.5075\textwidth}
    \vspace{0pt}\centering
    \begin{subfigure}[t]{0.49\linewidth}
      \vspace{0pt}\centering
      \includegraphics[width=\linewidth]{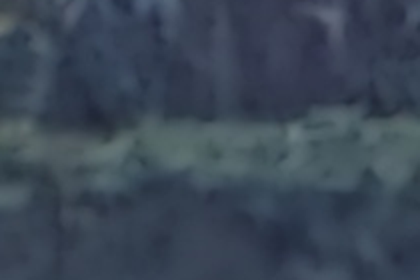}
      \caption*{(a1) LQ patch}
    \end{subfigure}\hfill%
    \begin{subfigure}[t]{0.49\linewidth}
      \vspace{0pt}\centering
      \includegraphics[width=\linewidth]{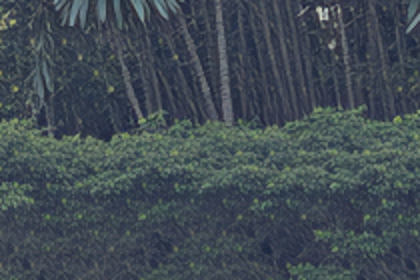}
      \caption*{(b1) $\text{Base}_{\text{w/ ATG}}$}
    \end{subfigure}
    \par\vspace{1pt}
    \begin{subfigure}[t]{0.49\linewidth}
      \vspace{0pt}\centering
      \includegraphics[width=\linewidth]{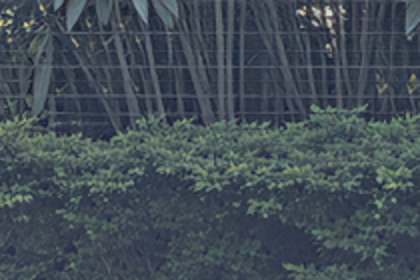}
      \caption*{(c1) $\text{Base}_{\text{w/ ATG}+\epsilon}$}
    \end{subfigure}\hfill%
    \begin{subfigure}[t]{0.49\linewidth}
      \vspace{0pt}\centering
      \includegraphics[width=\linewidth]{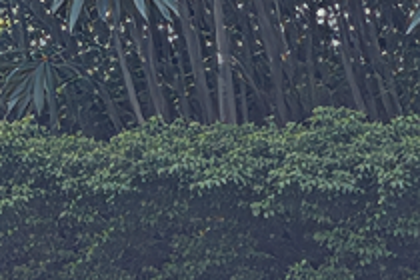}
      \caption*{(d1) $\text{Base}_{\text{w/ ATG\&NGFM}}$}
    \end{subfigure}
  \end{minipage}\par

  \vspace{1pt}
  
  \begin{subfigure}[t]{0.4825\textwidth}
    \vspace{0pt}\centering
    \includegraphics[width=\linewidth]{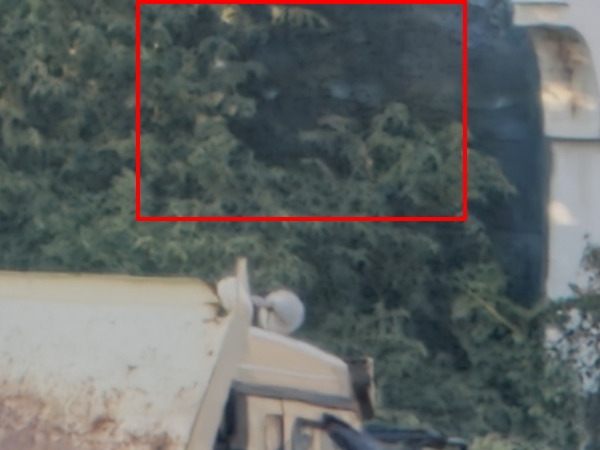}
    \caption*{LQ image from MobileSR-278}
  \end{subfigure}\hfill%
  \begin{minipage}[t]{0.5075\textwidth}
    \vspace{0pt}\centering
    \begin{subfigure}[t]{0.49\linewidth}
      \vspace{0pt}\centering
      \includegraphics[width=\linewidth]{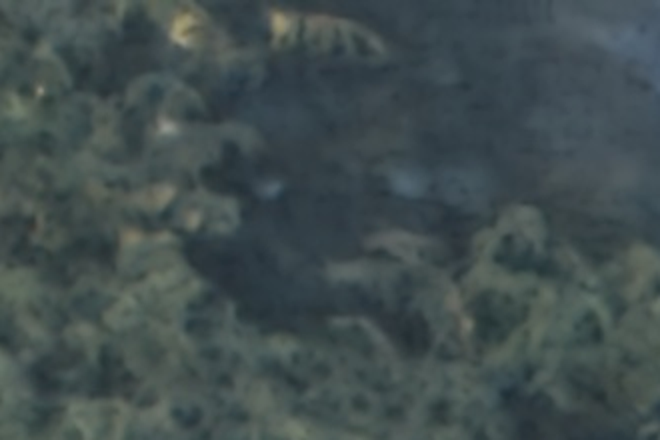}
      \caption*{(a2) LQ patch}
    \end{subfigure}\hfill%
    \begin{subfigure}[t]{0.49\linewidth}
      \vspace{0pt}\centering
      \includegraphics[width=\linewidth]{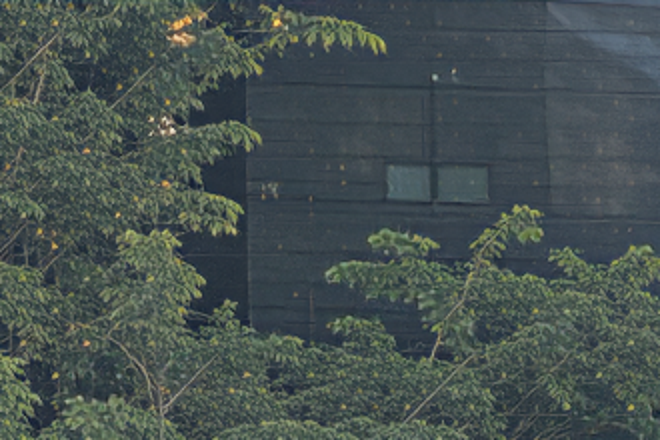}
      \caption*{(b2) $\text{Base}_{\text{w/ ATG}}$}
    \end{subfigure}
    \par\vspace{1pt}
    \begin{subfigure}[t]{0.49\linewidth}
      \vspace{0pt}\centering
      \includegraphics[width=\linewidth]{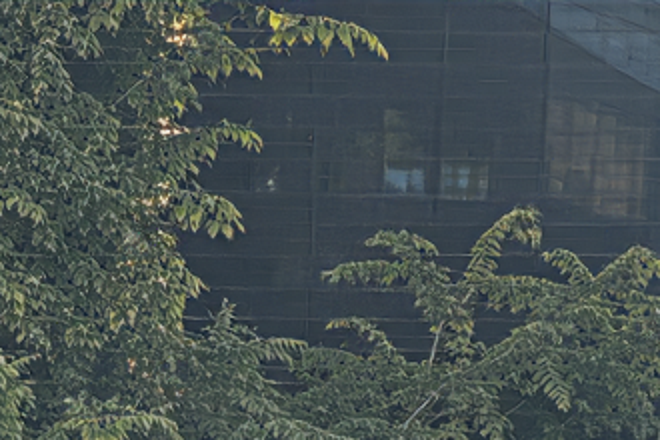}
      \caption*{(c2) $\text{Base}_{\text{w/ ATG}+\epsilon}$}
    \end{subfigure}\hfill%
    \begin{subfigure}[t]{0.49\linewidth}
      \vspace{0pt}\centering
      \includegraphics[width=\linewidth]{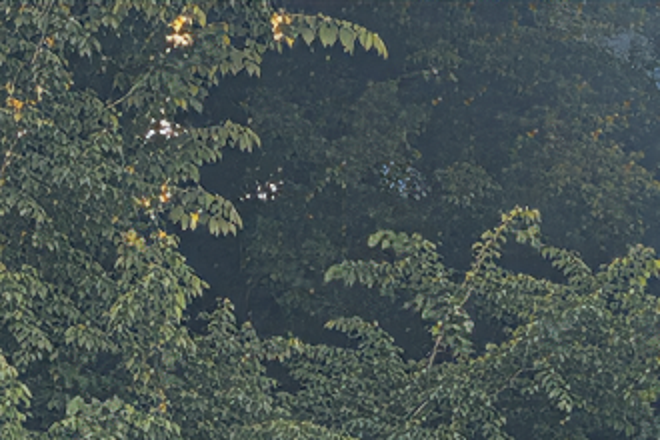}
      \caption*{(d2) $\text{Base}_{\text{w/ ATG\&NGFM}}$}
    \end{subfigure}
  \end{minipage}\par
  
  \vspace{-3mm}
  \caption{Qualitative comparison of \emph{Base$_{\text{w/ ATG}}$}, \emph{Base$_{\text{w/ ATG}+\epsilon}$}, and \emph{Base$_{\text{w/ ATG\&NGFM}}$} on the MobileSR-278 benchmark. \emph{Base$_{\text{w/ ATG\&NGFM}}$} reduces periodic artifacts and reconstructs background structures and foliage details that are more consistent with the input observations.}
\label{fig:supp_ngfm_artifacts}
  \vspace{-3mm}
\end{figure*}

\noindent\textbf{Effect of NGFM on detail refinement.}
\Cref{fig:supp_ngfm_artifacts} compares the three variants on natural scenes.
Without re-noising, \emph{Base$_{\text{w/ ATG}}$} produces periodic artifacts in the vegetation in (b1) and the leaf textures in (b2), together with hallucinated background structures in (b2).
%
%
We hypothesize that these periodic artifacts partly stem from a mismatch between the restoration and pretraining input distributions.
Although unconstrained re-noising in \emph{Base$_{\text{w/ ATG}+\epsilon}$} alleviates the periodic artifacts, it introduces pronounced horizontal bands across the vegetation in (c1) and also hallucinates background structures in (c2).
%
%
In contrast, \emph{Base$_{\text{w/ ATG\&NGFM}}$} reconstructs well-defined stems without pronounced grid-like artifacts in (d1) and recovers background structures and foliage details that are more consistent with the input observations in (d2).
%
These results suggest that NGFM enables more faithful detail refinement, with fewer artifacts and greater consistency with the input observations.

\noindent\textbf{Effect of the re-noising scale.}
%
We compare $\sigma_{t_2}\in\{0,0.125,0.25,0.375\}$ while fixing $\sigma_{t_1}=0.5$.
The $\sigma_{t_2}=0$ reference corresponds to \emph{Base$_{\text{w/ ATG}}$}, which omits second-stage refinement.
As shown in \cref{tab:supp_ngfm_noise_scale}, the small scale $\sigma_{t_2}=0.125$ offers limited gains over this reference and worsens DISTS and FID.
Compared with $\sigma_{t_2}=0.125$, the default setting $\sigma_{t_2}=0.25$ improves all seven reported metrics, suggesting that a moderate re-noising scale supports more effective detail refinement.
Further increasing the scale to $0.375$ improves LPIPS, DISTS, and FID but worsens all four no-reference metrics relative to $0.25$, indicating that stronger re-noising does not yield consistent gains across metrics.
%
Although the zero-noise reference achieves the highest CLIPIQA+, $\sigma_{t_2}=0.25$ improves the other six metrics and reduces the periodic artifacts illustrated in \cref{fig:supp_ngfm_artifacts}.
Considering these quantitative and qualitative results, we retain $\sigma_{t_2}=0.25$ as the default, as it combines improved detail refinement with the best NIQE, MUSIQ, and MANIQA scores within the reported range.

\begin{table}[!t]
\centering
\caption{Effect of the second-step re-noising scale on ScreenSR~\cite{VOSR}, with $\sigma_{t_1}=0.5$. The zero-noise reference is \emph{Base$_{\text{w/ ATG}}$}, which omits second-stage refinement.}
\label{tab:supp_ngfm_noise_scale}
\small
\setlength{\tabcolsep}{6pt}
\begin{tabular}{cccccccc}
\toprule
$\sigma_{t_2}$
& LPIPS$\downarrow$
& DISTS$\downarrow$
& FID$\downarrow$
& NIQE$\downarrow$
& MUSIQ$\uparrow$
& MANIQA$\uparrow$
& CLIPIQA+$\uparrow$ \\
\midrule
0
& 0.2357 & 0.1566 & 81.86 & 4.57 & 73.65 & 0.7204 & \textbf{0.6786} \\
0.125
& 0.2345 & 0.1582 & 82.98 & 4.51 & 73.01 & 0.7183 & 0.6333 \\
0.25
& 0.2314 & 0.1536 & 78.46 & \textbf{4.37} & \textbf{73.85} & \textbf{0.7239} & 0.6639 \\
0.375
& \textbf{0.2308} & \textbf{0.1522} & \textbf{77.89} & 4.42 & 73.75 & 0.7187 & 0.6499 \\
\bottomrule
\end{tabular}
\end{table}

\section{Ablation of DMSD Supervision}
\label{sec:supp_dmsd_ablation}

As described in 
Sec.~3.3, DMSD uses real HQ images for distribution matching and a frozen diffusion teacher for semantic refinement.
We evaluate this design on ScreenSR~\cite{VOSR} by varying the generative objective applied to the final reconstruction $\widehat{\bm{x}}_H$ and the noise range used for distillation.
All variants use ATG with $\rho=0.35$ and the same NGFM configuration.
We use $0.5\,\mathcal{L}_{\mathrm{dist}}$ for adversarial distribution matching, and $\mathcal{L}_{\mathrm{VSD}}$ and $\mathcal{L}_{\mathrm{CSD}}$ denote the objectives whose gradients are given in \cref{eq:supp_dmso_vsd,eq:supp_dmso_csd}, respectively.

\begin{table*}[!t]
\centering
\caption{Quantitative comparison of optimization objectives on ScreenSR~\cite{VOSR}.
All variants retain the reconstruction losses and the anchor adversarial loss in Eq.~(17); only the objective applied to the final reconstruction varies.
All variants use $\rho=0.35$, and distillation uses the uncapped noise range.}

\label{tab:supp_dmsd_objectives}
\vspace{-3mm}
\small
\setlength{\tabcolsep}{6pt}
\begin{tabular}{lccccccc}
\toprule
Optimization objective
& LPIPS$\downarrow$
& DISTS$\downarrow$
& FID$\downarrow$
& NIQE$\downarrow$
& MUSIQ$\uparrow$
& MANIQA$\uparrow$
& CLIPIQA+$\uparrow$ \\
\midrule
$\mathcal{L}_{\mathrm{VSD}}$
& \textbf{0.2249} & 0.1527 & \textbf{77.53} & 4.59 & 73.07 & 0.7067 & 0.5936 \\
$\mathcal{L}_{\mathrm{CSD}}$
& 0.2251 & 0.1551 & 79.75 & 4.55 & 73.02 & 0.7072 & 0.5887 \\
$0.5\,\mathcal{L}_{\mathrm{dist}}$
& 0.2314 & 0.1536 & 78.46 & 4.37 & 73.85 & 0.7239 & \textbf{0.6639} \\
$0.5\,\mathcal{L}_{\mathrm{dist}}+\mathcal{L}_{\mathrm{VSD}}$
& 0.2337 & 0.1520 & 79.24 & 4.40 & \textbf{74.05} & 0.7273 & 0.6622 \\
$0.5\,\mathcal{L}_{\mathrm{dist}}+\mathcal{L}_{\mathrm{CSD}}$
& 0.2318 & \textbf{0.1519} & 79.87 & \textbf{4.32} & 73.73 & \textbf{0.7302} & 0.6576 \\
\bottomrule
\end{tabular}
\vspace{-3mm}
\end{table*}

\begin{table*}[!t]
\centering
\caption{Effect of the distillation noise range on ScreenSR~\cite{VOSR}. 
{All variants retain the reconstruction losses and the anchor adversarial loss in Eq.~(17); only the generative objective applied to the final reconstruction is varied.}
All variants use $\rho=0.35$. Both $\mathcal{L}_{\mathrm{VSD}}^{\mathrm{cap}}$ and $\mathcal{L}_{\mathrm{sem}}$ restrict distillation to $\sigma_t\leq\sigma_{t_2}$.}
\label{tab:supp_dmsd_noise_cap}
\vspace{-3mm}
\small
\setlength{\tabcolsep}{6pt}
\begin{tabular}{lccccccc}
\toprule
Optimization objective
& LPIPS$\downarrow$
& DISTS$\downarrow$
& FID$\downarrow$
& NIQE$\downarrow$
& MUSIQ$\uparrow$
& MANIQA$\uparrow$
& CLIPIQA+$\uparrow$ \\
\midrule
$0.5\,\mathcal{L}_{\mathrm{dist}}$
& 0.2314 & 0.1536 & 78.46 & 4.37 & 73.85 & 0.7239 & \textbf{0.6639} \\
$0.5\,\mathcal{L}_{\mathrm{dist}}+\mathcal{L}_{\mathrm{VSD}}$
& 0.2337 & 0.1520 & 79.24 & 4.40 & 74.05 & 0.7273 & 0.6622 \\
$0.5\,\mathcal{L}_{\mathrm{dist}}+\mathcal{L}_{\mathrm{VSD}}^{\mathrm{cap}}$
& 0.2335 & 0.1555 & 79.72 & 4.45 & \textbf{74.10} & 0.7292 & 0.6634 \\
$0.5\,\mathcal{L}_{\mathrm{dist}}+\mathcal{L}_{\mathrm{CSD}}$
& 0.2318 & 0.1519 & 79.87 & 4.32 & 73.73 & \textbf{0.7302} & 0.6576 \\
$0.5\,\mathcal{L}_{\mathrm{dist}}+\mathcal{L}_{\mathrm{sem}}$ (ours)
& \textbf{0.2311} & \textbf{0.1504} & \textbf{78.18} & \textbf{4.28} & 73.78 & 0.7267 & 0.6574 \\
\bottomrule
\end{tabular}
\vspace{-5mm}
\end{table*}

\begin{figure*}[!t]
  \centering
  \captionsetup[subfigure]{font=small, skip=2pt,
    justification=centering, singlelinecheck=false}

  \begin{subfigure}[t]{0.34\textwidth}
    \vspace{0pt}\centering
    \includegraphics[width=\linewidth]{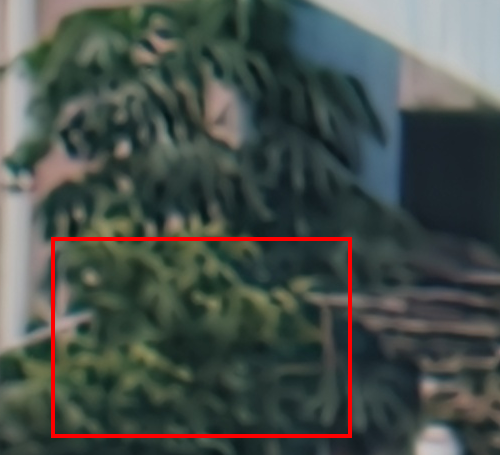}
    \caption*{LQ image from MobileSR-278}
  \end{subfigure}\hfill%
  \begin{minipage}[t]{0.65\textwidth}
    \vspace{0pt}\centering
    \begin{subfigure}[t]{0.325\linewidth}\vspace{0pt}\centering
      \includegraphics[width=\linewidth]{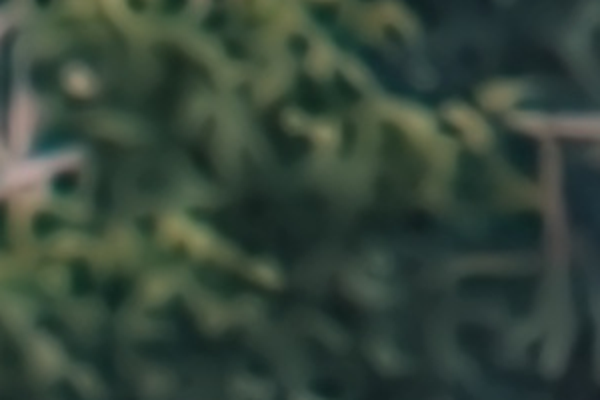}
      \caption*{(a1) LQ patch}
    \end{subfigure}\hfill%
    \begin{subfigure}[t]{0.325\linewidth}\vspace{0pt}\centering
      \includegraphics[width=\linewidth]{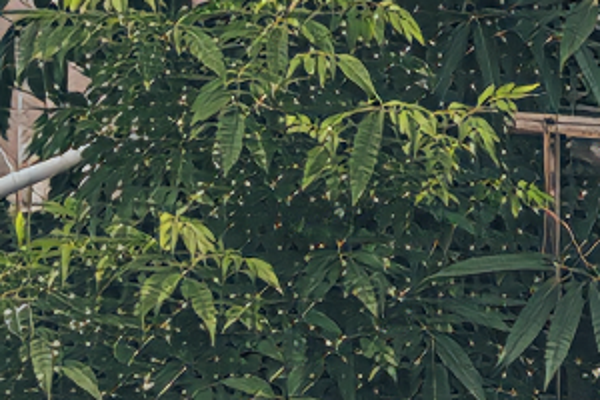}
      \caption*{(b1) $0.5\,\mathcal{L}_{\mathrm{dist}}$}
    \end{subfigure}\hfill%
    \begin{subfigure}[t]{0.325\linewidth}\vspace{0pt}\centering
      \includegraphics[width=\linewidth]{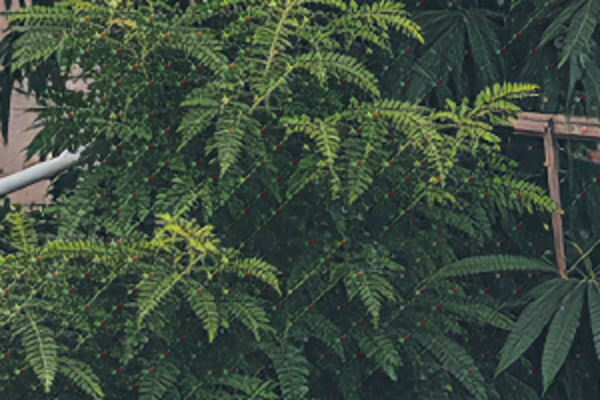}
      \caption*{(c1) $0.5\,\mathcal{L}_{\mathrm{dist}}+\mathcal{L}_{\mathrm{VSD}}$}
    \end{subfigure}\par\vspace{0pt}
    \begin{subfigure}[t]{0.325\linewidth}\vspace{0pt}\centering
      \includegraphics[width=\linewidth]{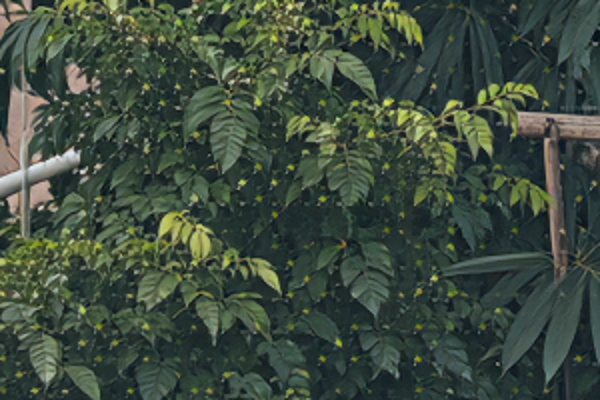}
      \caption*{(d1) $0.5\,\mathcal{L}_{\mathrm{dist}}+\mathcal{L}_{\mathrm{VSD}}^{\mathrm{cap}}$}
    \end{subfigure}\hfill%
    \begin{subfigure}[t]{0.325\linewidth}\vspace{0pt}\centering
      \includegraphics[width=\linewidth]{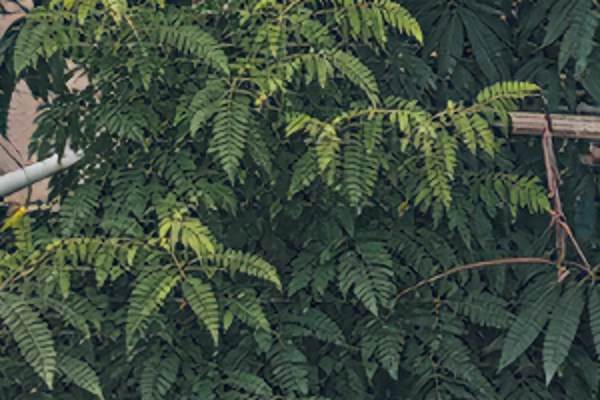}
      \caption*{(e1) $0.5\,\mathcal{L}_{\mathrm{dist}}+\mathcal{L}_{\mathrm{CSD}}$}
    \end{subfigure}\hfill%
    \begin{subfigure}[t]{0.325\linewidth}\vspace{0pt}\centering
      \includegraphics[width=\linewidth]{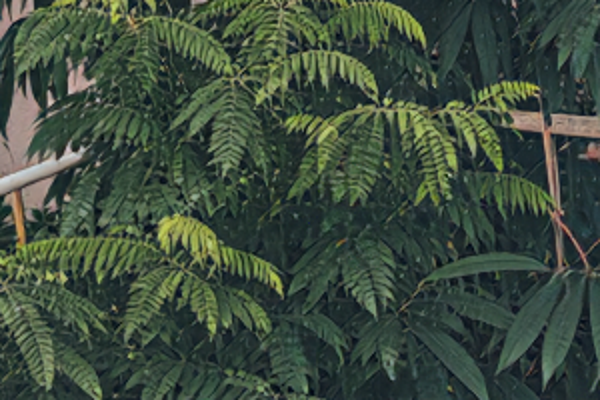}
      \caption*{(f1) $0.5\,\mathcal{L}_{\mathrm{dist}}+\mathcal{L}_{\mathrm{sem}}$ (ours)}
    \end{subfigure}
  \end{minipage}\par

  \vspace{1pt}

  \begin{subfigure}[t]{0.34\textwidth}
    \vspace{0pt}\centering
    \includegraphics[width=\linewidth]{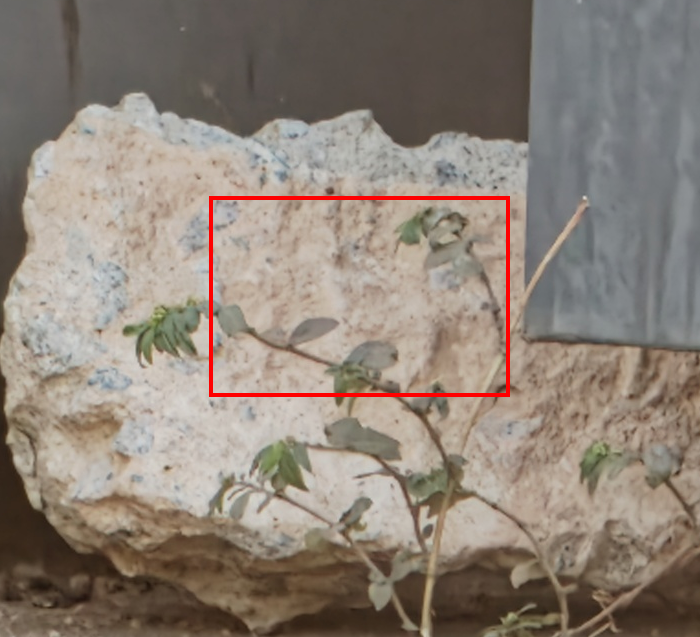}
    \caption*{LQ image from MobileSR-278}
  \end{subfigure}\hfill%
  \begin{minipage}[t]{0.65\textwidth}
    \vspace{0pt}\centering
    \begin{subfigure}[t]{0.325\linewidth}\vspace{0pt}\centering
      \includegraphics[width=\linewidth]{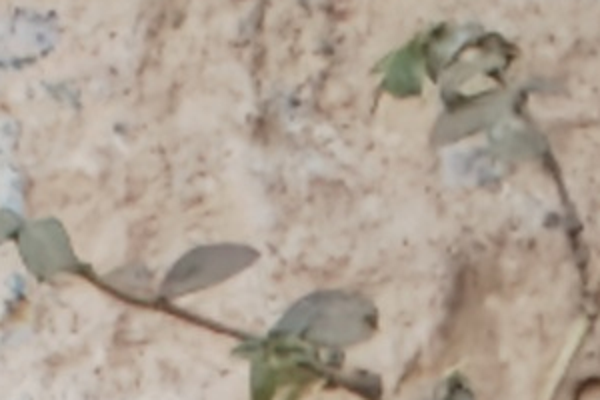}
      \caption*{(a2) LQ patch}
    \end{subfigure}\hfill%
    \begin{subfigure}[t]{0.325\linewidth}\vspace{0pt}\centering
      \includegraphics[width=\linewidth]{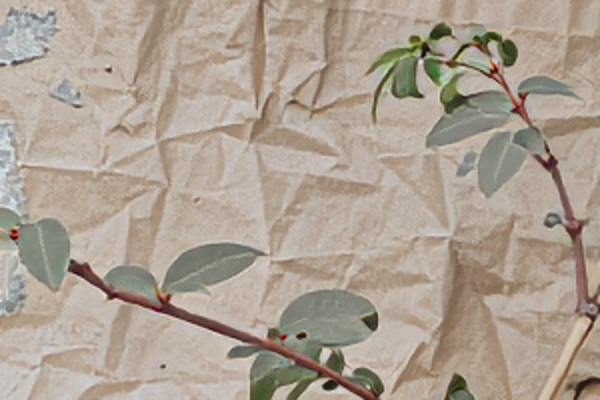}
      \caption*{(b2) $0.5\,\mathcal{L}_{\mathrm{dist}}$}
    \end{subfigure}\hfill%
    \begin{subfigure}[t]{0.325\linewidth}\vspace{0pt}\centering
      \includegraphics[width=\linewidth]{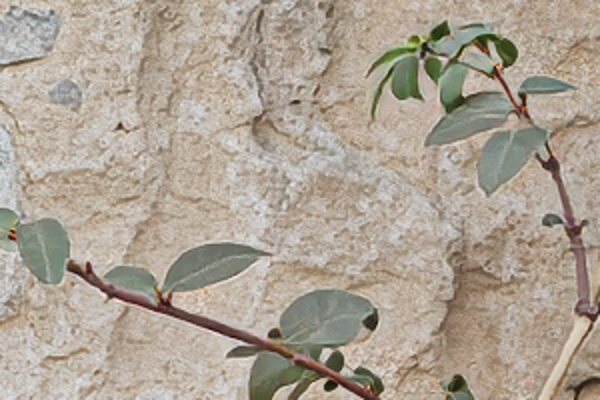}
      \caption*{(c2) $0.5\,\mathcal{L}_{\mathrm{dist}}+\mathcal{L}_{\mathrm{VSD}}$}
    \end{subfigure}\par\vspace{0pt}
    \begin{subfigure}[t]{0.325\linewidth}\vspace{0pt}\centering
      \includegraphics[width=\linewidth]{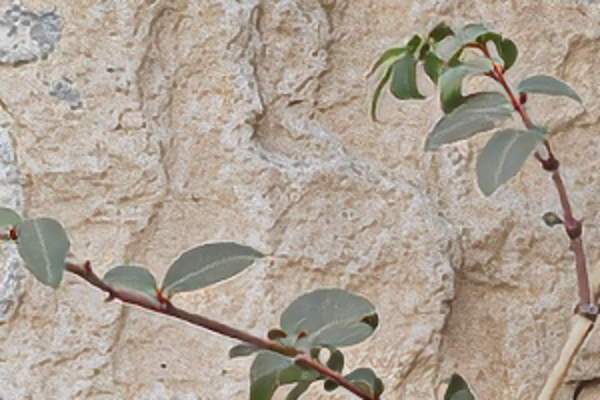}
      \caption*{(d2) $0.5\,\mathcal{L}_{\mathrm{dist}}+\mathcal{L}_{\mathrm{VSD}}^{\mathrm{cap}}$}
    \end{subfigure}\hfill%
    \begin{subfigure}[t]{0.325\linewidth}\vspace{0pt}\centering
      \includegraphics[width=\linewidth]{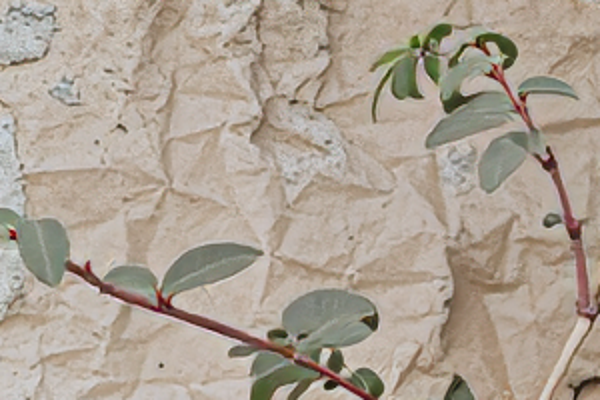}
      \caption*{(e2) $0.5\,\mathcal{L}_{\mathrm{dist}}+\mathcal{L}_{\mathrm{CSD}}$}
    \end{subfigure}\hfill%
    \begin{subfigure}[t]{0.325\linewidth}\vspace{0pt}\centering
      \includegraphics[width=\linewidth]{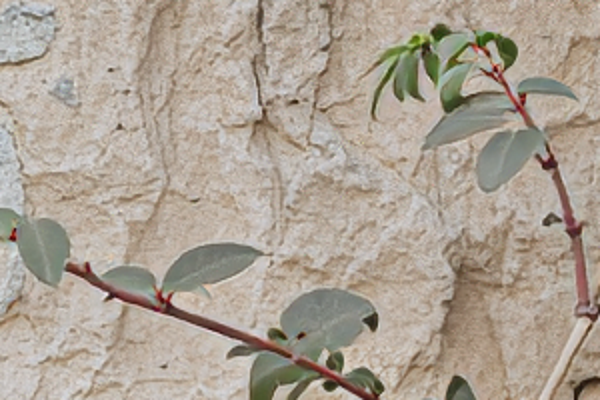}
      \caption*{(f2) $0.5\,\mathcal{L}_{\mathrm{dist}}+\mathcal{L}_{\mathrm{sem}}$ (ours)}
    \end{subfigure}
  \end{minipage}\par
  \vspace{-3mm}
  \caption{Qualitative comparison of different optimization objectives on two examples from the MobileSR-278 dataset. Compared with the alternative objectives, our DMSD objective produces more coherent and plausible local details.}
  \vspace{-3mm}
  \label{fig:supp_dmsd_loss_ablation}
\end{figure*}

\noindent\textbf{Effect of the supervision objective.}
\Cref{tab:supp_dmsd_objectives} compares the individual objectives and their combinations without restricting the distillation noise range.
Among the evaluated variants, the model trained with $\mathcal{L}_{\mathrm{VSD}}$ achieves the lowest LPIPS ($0.2249$) and FID ($77.53$).
However, both distillation-only variants perform worse than adversarial supervision alone ($0.5\,\mathcal{L}_{\mathrm{dist}}$) on all four reported no-reference metrics: NIQE, MUSIQ, MANIQA, and CLIPIQA+.
Combining $\mathcal{L}_{\mathrm{VSD}}$ with $0.5\,\mathcal{L}_{\mathrm{dist}}$ improves DISTS, MUSIQ, and MANIQA relative to adversarial supervision alone, while FID increases from $78.46$ to $79.24$.
Combining $\mathcal{L}_{\mathrm{CSD}}$ with the same adversarial objective improves DISTS from $0.1536$ to $0.1519$ and NIQE from $4.37$ to $4.32$, and yields the highest MANIQA ($0.7302$), although FID and CLIPIQA+ worsen.
The foliage example
in \cref{fig:supp_dmsd_loss_ablation} further illustrate the effect of the supervision objective.
With adversarial supervision alone, the reconstruction in (b1) contains scattered bright flecks and lacks coherent leaf structure.
Combining the adversarial objective with VSD introduces unpleasant diagonal streak-like artifacts in (c1).
In contrast, combining it with CSD produces more consistent leaf-shaped high-frequency details in (e1).
We next examine how restricting the distillation noise range affects the two combinations.

\noindent\textbf{Effect of the distillation noise range.}
{For $\mathcal{L}_{\mathrm{sem}}$, we use \cref{eq:supp_dmso_csd} with $\lambda_{\mathrm{cfg}}=2$ and $\sigma_t\leq\sigma_{t_2}$,
%
where $\sigma_{t_2}=0.25$ is the re-noising scale for the second refinement step in Eq.~(6) of the main paper and $\sigma_{t_1}=0.5$ is the scale used for the first flow update.} 
We denote the VSD objective in \cref{eq:supp_dmso_vsd} under the same guidance scale and noise restriction by $\mathcal{L}_{\mathrm{VSD}}^{\mathrm{cap}}$.
%
%
{\Cref{tab:supp_dmsd_noise_cap} compares VSD and CSD with and without a distillation noise cap under the same adversarial supervision $0.5\,\mathcal{L}_{\mathrm{dist}}$.
The capped variants evaluate the distillation loss only at noise levels $\sigma_t\leq\sigma_{t_2}=0.25$, while the uncapped variants use the original distillation noise range.}
Restricting the noise range for VSD improves MUSIQ and MANIQA, but worsens DISTS, FID, and NIQE.
For CSD, the same restriction lowers DISTS from $0.1519$ to $0.1504$, FID from $79.87$ to $78.18$, and NIQE from $4.32$ to $4.28$, although MANIQA decreases from $0.7302$ to $0.7267$.
The combination $0.5\,\mathcal{L}_{\mathrm{dist}}+\mathcal{L}_{\mathrm{sem}}$ achieves the lowest LPIPS, DISTS, FID, and NIQE among the variants in \cref{tab:supp_dmsd_noise_cap}.
The qualitative examples in \cref{fig:supp_dmsd_loss_ablation} are consistent with these results: compared with (c1), the capped VSD variant in (d1) resolves individual leaflets more clearly, although its foliage remains less coherent than that in (f1).
For CSD, restricting the noise range produces a more plausible granular rock texture in (f2), whereas the uncapped variant in (e2) exhibits stronger angular and fold-like artifacts.
Considering both the quantitative results and the qualitative comparisons, we use $0.5\,\mathcal{L}_{\mathrm{dist}}+\mathcal{L}_{\mathrm{sem}}$ as the DMSD objective in 
Eq.~(7).

\section{Inference Time}
\label{sec:complexity}

\Cref{tab:runtime} compares 
{end-to-end inference time}
across super-resolution methods, averaged over 50 images at $512\times512$ resolution on 
{a single NVIDIA A800 GPU}.
{Our baseline, \emph{Base}, operates directly in pixel space and completes two flow updates in $0.20$~s per image,} compared with $0.45$~s for StrSR~\cite{StrSR}.
ATG adds computation by allocating fine tokens to selected regions, improving the reconstruction of fine-grained details as illustrated in 
Fig.~3.
The full model delivers this improvement at $0.49$~s per image, keeping its inference time close to that of StrSR.

\begin{table}[h]
  \centering
  \caption{{Mean end-to-end inference time per image on a single NVIDIA A800 GPU. The fastest and second-fastest results are shown in \textcolor{red}{\textbf{red}} and \textcolor{blue}{\textbf{blue}}, respectively.}}
  \label{tab:runtime}
  \vspace{-3mm}
  \normalsize
  \renewcommand{\arraystretch}{1.08}
  \resizebox{\textwidth}{!}{%
  \begin{tabular}{@{}l*{11}{c}@{}}
    \toprule
    & FaithDiff~\cite{FaithDiff}
    & DiT4SR~\cite{DiT4SR}
    & OSEDiff~\cite{OSEDiff}
    & PiSA-SR~\cite{PiSA-SR}
    & TVT~\cite{TVT}
    & VOSR~\cite{VOSR}
    & GDPO-SR~\cite{GDPO-SR}
    & CODSR~\cite{CODSR}
    & StrSR~\cite{StrSR}
    & Base
    & Ours \\
    & {\footnotesize (SDXL)}
    & {\footnotesize (SD3.5)}
    & {\footnotesize (SD2.1)}
    & {\footnotesize (SD2.1)}
    & {\footnotesize (SD2.1)}
    & {\footnotesize (From scratch)}
    & {\footnotesize (SD2.1)}
    & {\footnotesize (SD2.1)}
    & {\footnotesize (Z-Image)}
    & {\footnotesize (L2P)}
    & {\footnotesize (L2P)} \\
    \midrule
    Inference time (s)$\downarrow$
    & 1.82
    & 5.71
    & \textcolor{blue}{\textbf{0.12}}
    & \textcolor{red}{\textbf{0.09}}
    & 0.29
    & 0.32
    & 0.17
    & 0.13
    & 0.45
    & 0.20
    & 0.49 \\
    \bottomrule
  \end{tabular}%
  }
  \vspace{-3mm}
\end{table}

\section{More Qualitative Comparisons}
\label{sec:visual}
\begin{figure*}[t]
\centering
\captionsetup{font=small}


\begingroup
\captionsetup[subfigure]{
  font=small,
  skip=2pt,
  belowskip=0pt,
  justification=centering,
  singlelinecheck=false
}

\begin{subfigure}[t]{0.345\textwidth}
  \vspace{0pt}
  \centering
  \includegraphics[width=\linewidth]{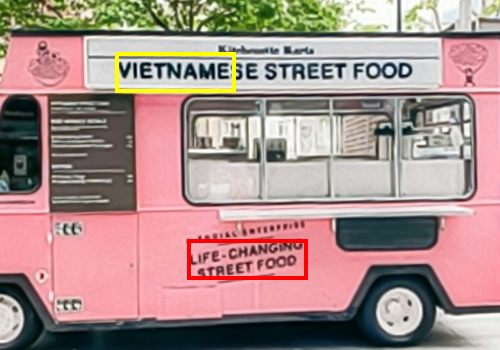}
  \caption*{LQ image from ScreenSR~\cite{VOSR}}
\end{subfigure}\hfill%
\begin{minipage}[t]{0.65\textwidth}
  \vspace{0pt}
  \centering

  \begin{subfigure}[t]{0.245\linewidth}
    \vspace{0pt}
    \centering
    \includegraphics[width=\linewidth]{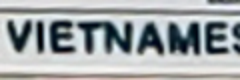}\par\nointerlineskip
    \includegraphics[width=\linewidth]{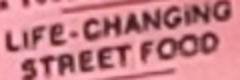}
    \caption*{(a1) LQ patch}
  \end{subfigure}\hfill%
  \begin{subfigure}[t]{0.245\linewidth}
    \vspace{0pt}
    \centering
    \includegraphics[width=\linewidth]{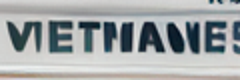}\par\nointerlineskip
    \includegraphics[width=\linewidth]{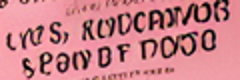}
    \caption*{(b1) FaithDiff~\cite{FaithDiff}}
  \end{subfigure}\hfill%
  \begin{subfigure}[t]{0.245\linewidth}
    \vspace{0pt}
    \centering
    \includegraphics[width=\linewidth]{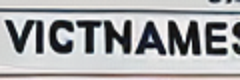}\par\nointerlineskip
    \includegraphics[width=\linewidth]{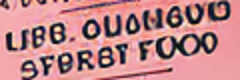}
    \caption*{(c1) PiSA-SR~\cite{PiSA-SR}}
  \end{subfigure}\hfill%
  \begin{subfigure}[t]{0.245\linewidth}
    \vspace{0pt}
    \centering
    \includegraphics[width=\linewidth]{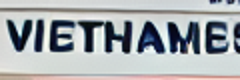}\par\nointerlineskip
    \includegraphics[width=\linewidth]{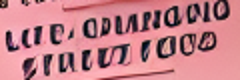}
    \caption*{(d1) TVT~\cite{TVT}}
  \end{subfigure}
  \par
  \vspace{0.5pt}
  \begin{subfigure}[t]{0.245\linewidth}
    \vspace{0pt}
    \centering
    \includegraphics[width=\linewidth]{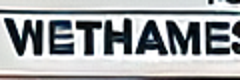}\par\nointerlineskip
    \includegraphics[width=\linewidth]{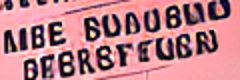}
    \caption*{(e1) HYPIR~\cite{HYPIR}}
  \end{subfigure}\hfill%
  \begin{subfigure}[t]{0.245\linewidth}
    \vspace{0pt}
    \centering
    \includegraphics[width=\linewidth]{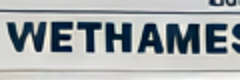}\par\nointerlineskip
    \includegraphics[width=\linewidth]{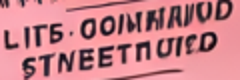}
    \caption*{(f1) VOSR~\cite{VOSR}}
  \end{subfigure}\hfill%
  \begin{subfigure}[t]{0.245\linewidth}
    \vspace{0pt}
    \centering
    \includegraphics[width=\linewidth]{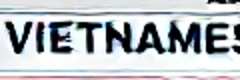}\par\nointerlineskip
    \includegraphics[width=\linewidth]{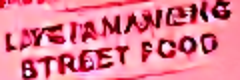}
    \caption*{(g1) StrSR~\cite{StrSR}}
  \end{subfigure}\hfill%
  \begin{subfigure}[t]{0.245\linewidth}
    \vspace{0pt}
    \centering
    \includegraphics[width=\linewidth]{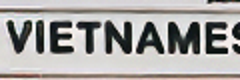}\par\nointerlineskip
    \includegraphics[width=\linewidth]{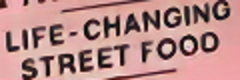}
    \caption*{(h1) Ours}
  \end{subfigure}
\end{minipage}
\par
\endgroup

\vspace{1pt} 

\begin{subfigure}[t]{0.345\textwidth} 
  \vspace{0pt}
  \centering
  \includegraphics[width=\linewidth]{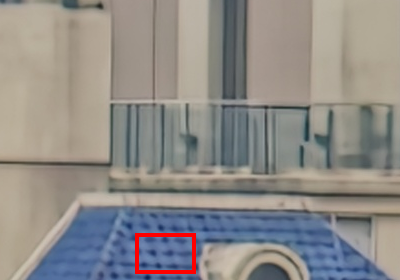}
  \vspace{-12pt}\caption*{\small LQ image from MobileSR-278}
\end{subfigure}
\hfill
\begin{subfigure}[t]{0.65\textwidth} 
  \vspace{0pt}
  \centering
  \begin{subfigure}[t]{0.245\linewidth}
    \centering\includegraphics[width=\linewidth]{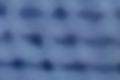}
    \vspace{-12pt}\caption*{\small(a2) LQ patch}
  \end{subfigure}\hfill
  \begin{subfigure}[t]{0.245\linewidth}
    \centering\includegraphics[width=\linewidth]{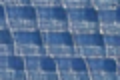}
    \vspace{-12pt}\caption*{\small(b2) DiT4SR~\cite{DiT4SR}}
  \end{subfigure}\hfill
  \begin{subfigure}[t]{0.245\linewidth}
    \centering\includegraphics[width=\linewidth]{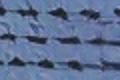}
    \vspace{-12pt}\caption*{\small(c2) OSEDiff~\cite{OSEDiff}}
  \end{subfigure}\hfill
  \begin{subfigure}[t]{0.245\linewidth}
    \centering\includegraphics[width=\linewidth]{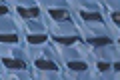}
    \vspace{-12pt}\caption*{\small(d2) PiSA-SR~\cite{PiSA-SR}}
  \end{subfigure}

  \vspace{0.5pt}

  \begin{subfigure}[t]{0.245\linewidth}
    \centering\includegraphics[width=\linewidth]{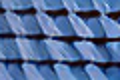}
    \vspace{-12pt}\caption*{\small(e2) HYPIR~\cite{HYPIR}}
  \end{subfigure}\hfill
  \begin{subfigure}[t]{0.245\linewidth}
    \centering\includegraphics[width=\linewidth]{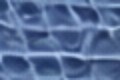}
    \vspace{-12pt}\caption*{\small(f2) VOSR~\cite{VOSR}}
  \end{subfigure}\hfill
  \begin{subfigure}[t]{0.245\linewidth}
    \centering\includegraphics[width=\linewidth]{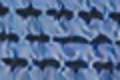}
    \vspace{-12pt}\caption*{\small(g2) CODSR~\cite{CODSR}}
  \end{subfigure}\hfill
  \begin{subfigure}[t]{0.245\linewidth}
    \centering\includegraphics[width=\linewidth]{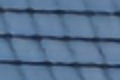}
    \vspace{-12pt}\caption*{\small(h2) Ours}
  \end{subfigure}

\end{subfigure}

\vspace{1pt} 

\begin{subfigure}[t]{0.345\textwidth} 
  \vspace{0pt}
  \centering
  \includegraphics[width=\linewidth]{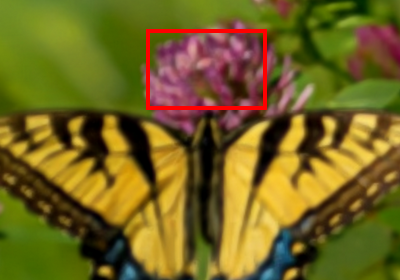}
  \vspace{-12pt}\caption*{\small LQ image from ScreenSR~\cite{VOSR}}
\end{subfigure}
\hfill
\begin{subfigure}[t]{0.65\textwidth} 
  \vspace{0pt}
  \centering
  \begin{subfigure}[t]{0.245\linewidth}
    \centering\includegraphics[width=\linewidth]{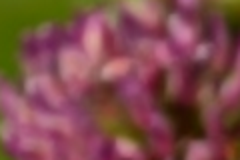}
    \vspace{-12pt}\caption*{\small(a3) LQ patch}
  \end{subfigure}\hfill
  \begin{subfigure}[t]{0.245\linewidth}
    \centering\includegraphics[width=\linewidth]{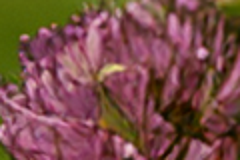}
    \vspace{-12pt}\caption*{\small(b3) FaithDiff~\cite{FaithDiff}}
  \end{subfigure}\hfill
  \begin{subfigure}[t]{0.245\linewidth}
    \centering\includegraphics[width=\linewidth]{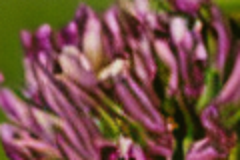}
    \vspace{-12pt}\caption*{\small(c3) DiT4SR~\cite{DiT4SR}}
  \end{subfigure}\hfill
  \begin{subfigure}[t]{0.245\linewidth}
    \centering\includegraphics[width=\linewidth]{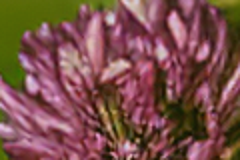}
    \vspace{-12pt}\caption*{\small(d3) PiSA-SR~\cite{PiSA-SR}}
  \end{subfigure}

  \vspace{0.5pt}

  \begin{subfigure}[t]{0.245\linewidth}
    \centering\includegraphics[width=\linewidth]{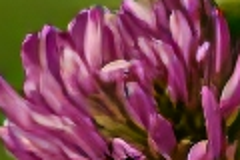}
    \vspace{-12pt}\caption*{\small(e3) FluxSR~\cite{FluxSR}}
  \end{subfigure}\hfill
  \begin{subfigure}[t]{0.245\linewidth}
    \centering\includegraphics[width=\linewidth]{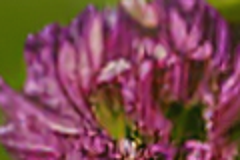}
    \vspace{-12pt}\caption*{\small(f3) CODSR~\cite{CODSR}}
  \end{subfigure}\hfill
  \begin{subfigure}[t]{0.245\linewidth}
    \centering\includegraphics[width=\linewidth]{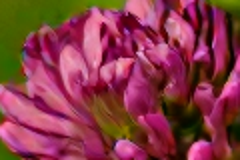}
    \vspace{-12pt}\caption*{\small(g3) StrSR~\cite{StrSR}}
  \end{subfigure}\hfill
  \begin{subfigure}[t]{0.245\linewidth}
    \centering\includegraphics[width=\linewidth]{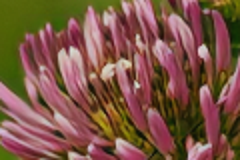}
    \vspace{-12pt}\caption*{\small(h3) Ours}
  \end{subfigure}

\end{subfigure}

\caption{
{Qualitative comparisons} of different methods on the ScreenSR~\cite{VOSR} dataset and MobileSR-278 dataset. 
%
%
Compared with competing methods, ours produces more legible text consistent with the input, more coherent regular structures, and more natural fine details in the flower petals.
%
}
\label{fig: sup_qual_comp_1}
\vspace{-6mm}
\end{figure*}

\begin{figure*}[t]
\centering
\captionsetup{font=small}

\begin{subfigure}[t]{0.345\textwidth} 
  \vspace{0pt}
  \centering
  \includegraphics[width=\linewidth]{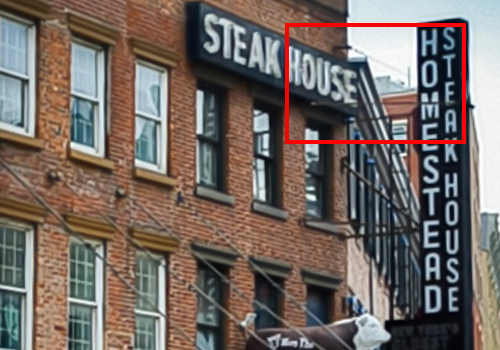}
  \vspace{-12pt}\caption*{\small LQ image from ScreenSR~\cite{VOSR}}
\end{subfigure}
\hfill
\begin{subfigure}[t]{0.65\textwidth} 
  \vspace{0pt}
  \centering
  \begin{subfigure}[t]{0.245\linewidth}
    \centering\includegraphics[width=\linewidth]{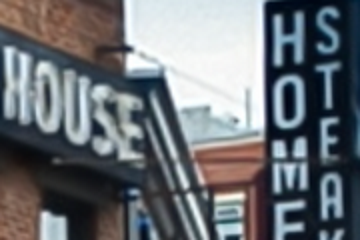}
    \vspace{-12pt}\caption*{\small(a1) LQ patch}
  \end{subfigure}\hfill
  \begin{subfigure}[t]{0.245\linewidth}
    \centering\includegraphics[width=\linewidth]{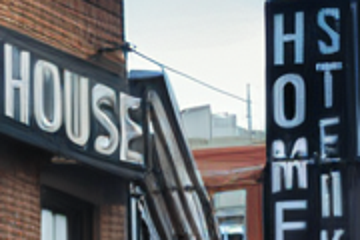}
    \vspace{-12pt}\caption*{\small(b1) FaithDiff~\cite{FaithDiff}}
  \end{subfigure}\hfill
  \begin{subfigure}[t]{0.245\linewidth}
    \centering\includegraphics[width=\linewidth]{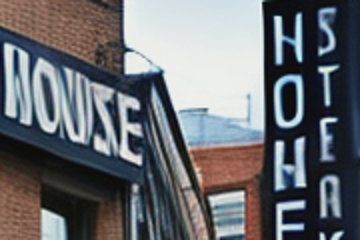}
    \vspace{-12pt}\caption*{\small(c1) OSEDiff~\cite{OSEDiff}}
  \end{subfigure}\hfill
  \begin{subfigure}[t]{0.245\linewidth}
    \centering\includegraphics[width=\linewidth]{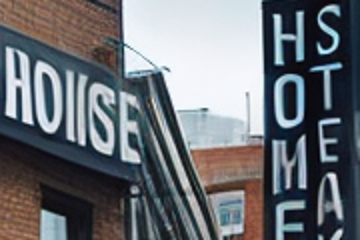}
    \vspace{-12pt}\caption*{\small(d1) GDPO-SR~\cite{GDPO-SR}}
  \end{subfigure}

  \vspace{0.5pt}

  \begin{subfigure}[t]{0.245\linewidth}
    \centering\includegraphics[width=\linewidth]
    {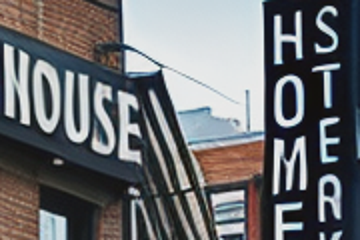}
    \vspace{-12pt}\caption*{\small(e1) PiSA-SR~\cite{PiSA-SR}}
  \end{subfigure}\hfill
  \begin{subfigure}[t]{0.245\linewidth}
    \centering\includegraphics[width=\linewidth]
    {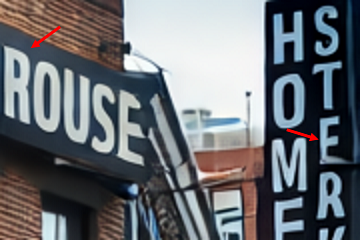}
    \vspace{-12pt}\caption*{\small(f1) VOSR~\cite{VOSR}}
  \end{subfigure}\hfill
  \begin{subfigure}[t]{0.245\linewidth}
    \centering\includegraphics[width=\linewidth]{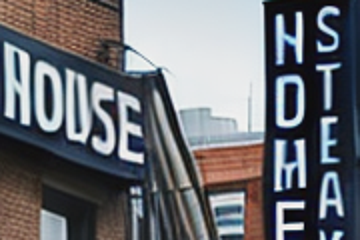}
    \vspace{-12pt}\caption*{\small(g1) CODSR~\cite{CODSR}}
  \end{subfigure}\hfill
  \begin{subfigure}[t]{0.245\linewidth}
    \centering\includegraphics[width=\linewidth]{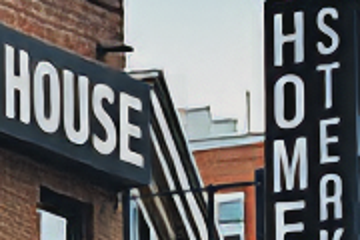}
    \vspace{-12pt}\caption*{\small(h1) Ours}
  \end{subfigure}

\end{subfigure}

\vspace{1pt} 

\begin{subfigure}[t]{0.345\textwidth} 
  \vspace{0pt}
  \centering
  \includegraphics[width=\linewidth]{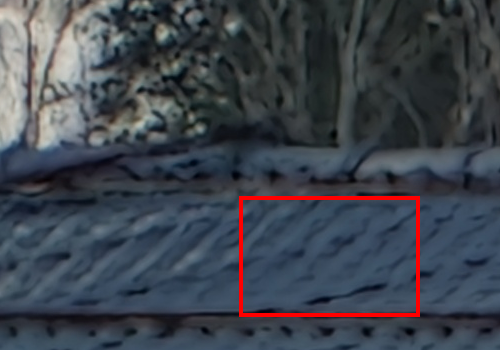}
  \vspace{-12pt}\caption*{\small LQ image from MobileSR-278}
\end{subfigure}
\hfill
\begin{subfigure}[t]{0.65\textwidth} 
  \vspace{0pt}
  \centering
  \begin{subfigure}[t]{0.245\linewidth}
    \centering\includegraphics[width=\linewidth]{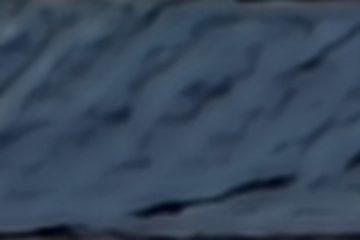}
    \vspace{-12pt}\caption*{\small(a2) LQ patch}
  \end{subfigure}\hfill
  \begin{subfigure}[t]{0.245\linewidth}
    \centering\includegraphics[width=\linewidth]{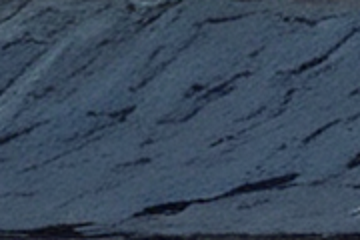}
    \vspace{-12pt}\caption*{\small(b2) FaithDiff~\cite{FaithDiff}}
  \end{subfigure}\hfill
  \begin{subfigure}[t]{0.245\linewidth}
    \centering\includegraphics[width=\linewidth]{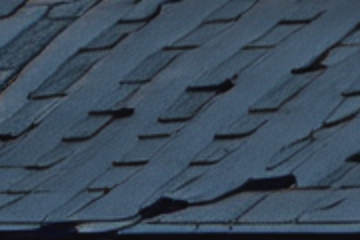}
    \vspace{-12pt}\caption*{\small(c2) DiT4SR~\cite{DiT4SR}}
  \end{subfigure}\hfill
  \begin{subfigure}[t]{0.245\linewidth}
    \centering\includegraphics[width=\linewidth]{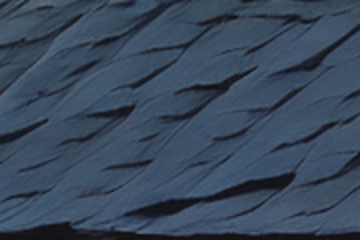}
    \vspace{-12pt}\caption*{\small(d2) PiSA-SR~\cite{PiSA-SR}}
  \end{subfigure}

  \vspace{0.5pt}

  \begin{subfigure}[t]{0.245\linewidth}
    \centering\includegraphics[width=\linewidth]{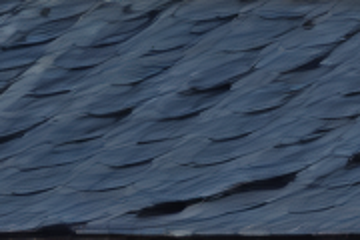}
    \vspace{-12pt}\caption*{\small(e2) TVT~\cite{TVT}}
  \end{subfigure}\hfill
  \begin{subfigure}[t]{0.245\linewidth}
    \centering\includegraphics[width=\linewidth]{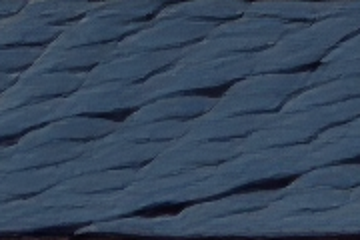}
    \vspace{-12pt}\caption*{\small(f2) FluxSR~\cite{FluxSR}}
  \end{subfigure}\hfill
  \begin{subfigure}[t]{0.245\linewidth}
    \centering\includegraphics[width=\linewidth]{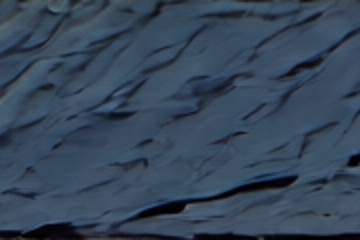}
    \vspace{-12pt}\caption*{\small(g2) VOSR~\cite{VOSR}}
  \end{subfigure}\hfill
  \begin{subfigure}[t]{0.245\linewidth}
    \centering\includegraphics[width=\linewidth]{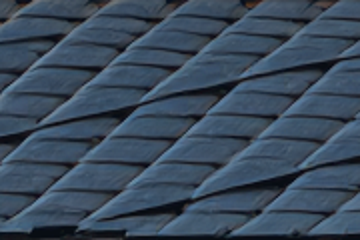}
    \vspace{-12pt}\caption*{\small(h2) Ours}
  \end{subfigure}

\end{subfigure}

\vspace{1pt} 

\begin{subfigure}[t]{0.345\textwidth} 
  \vspace{0pt}
  \centering
  \includegraphics[width=\linewidth]{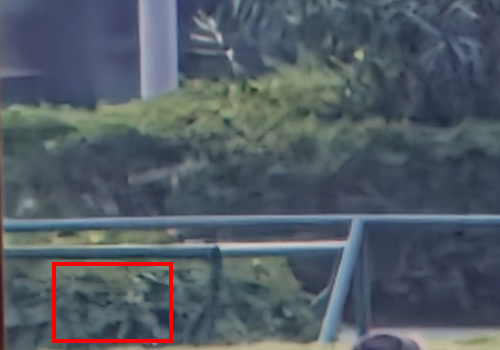}
  \vspace{-12pt}\caption*{\small LQ image from MobileSR-278}
\end{subfigure}
\hfill
\begin{subfigure}[t]{0.65\textwidth} 
  \vspace{0pt}
  \centering
  \begin{subfigure}[t]{0.245\linewidth}
    \centering\includegraphics[width=\linewidth]{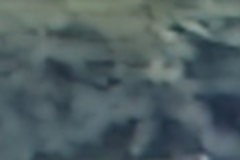}
    \vspace{-12pt}\caption*{\small(a3) LQ patch}
  \end{subfigure}\hfill
  \begin{subfigure}[t]{0.245\linewidth}
    \centering\includegraphics[width=\linewidth]{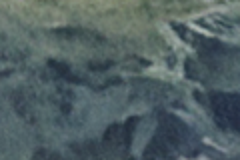}
    \vspace{-12pt}\caption*{\small(b3) FaithDiff~\cite{FaithDiff}}
  \end{subfigure}\hfill
  \begin{subfigure}[t]{0.245\linewidth}
    \centering\includegraphics[width=\linewidth]{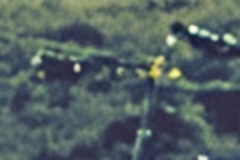}
    \vspace{-12pt}\caption*{\small(c3) DiT4SR~\cite{DiT4SR}}
  \end{subfigure}\hfill
  \begin{subfigure}[t]{0.245\linewidth}
    \centering\includegraphics[width=\linewidth]{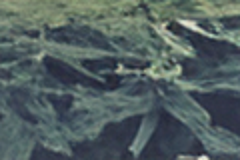}
    \vspace{-12pt}\caption*{\small(d3) PiSA-SR~\cite{PiSA-SR}}\end{subfigure}

  \vspace{0.5pt}

  \begin{subfigure}[t]{0.245\linewidth}
    \centering\includegraphics[width=\linewidth]{sec/supp/vis/Dengta/11/FaithDiff_patch.png}
    \vspace{-12pt}\caption*{\small(e3) FluxSR~\cite{FluxSR}}
  \end{subfigure}\hfill
  \begin{subfigure}[t]{0.245\linewidth}
    \centering\includegraphics[width=\linewidth]{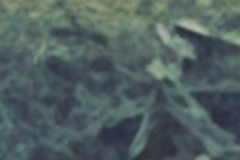}
    \vspace{-12pt}\caption*{\small(f3) GDPO-SR~\cite{GDPO-SR}}
  \end{subfigure}\hfill
  \begin{subfigure}[t]{0.245\linewidth}
    \centering\includegraphics[width=\linewidth]{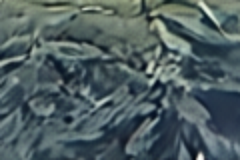}
    \vspace{-12pt}\caption*{\small(g3) VOSR~\cite{VOSR}}
  \end{subfigure}
  \begin{subfigure}[t]{0.245\linewidth}
    \centering\includegraphics[width=\linewidth]{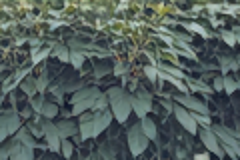}
    \vspace{-12pt}\caption*{\small(h3) Ours}
  \end{subfigure}

\end{subfigure}

\caption{
Qualitative comparisons of different methods on the ScreenSR~\cite{VOSR} dataset and MobileSR-278 dataset. 
%
%
%
Compared with competing methods, our method produces more legible text consistent with the input, preserves the regular arrangement of roof tiles, and reveals finer foliage details.
%
}
\label{fig: sup_qual_comp_2}
\vspace{-6mm}
\end{figure*}

In this section, we present additional visual {comparisons with state-of-the-art
methods~\cite{FaithDiff, DiT4SR, OSEDiff, PiSA-SR, TVT, VOSR, GDPO-SR,CODSR,StrSR, HYPIR, FluxSR} on the ScreenSR and MobileSR-278 benchmarks.}
%
As shown in \cref{fig: sup_qual_comp_1} and \cref{fig: sup_qual_comp_2}, our proposed method recovers more faithful structures, text, and fine details while remaining consistent with the input observations.

\section{Limitations}
\label{sec:supp_limitations}

NGFM computes an approximate null-space projection using a local linearization of $D_\phi$ and a truncated conjugate-gradient solver, so its observation-preserving property is local and approximate.
Reconstruction-gain prediction and the Jacobian--vector and vector--Jacobian products required for projection also introduce additional inference cost.
Developing more accurate and efficient projection solvers is a direction for future work.




\end{document}